\pdfoutput=1
\documentclass[10pt,twocolumn,letterpaper]{article}

\usepackage{pwp}

\usepackage{microtype}

\usepackage{multirow}

\usepackage{colortbl}
\usepackage{tabularx}
\definecolor{pwprow}{RGB}{232,240,249}
\definecolor{grouprow}{RGB}{222,239,214}

\definecolor{pwpnavy}{RGB}{38,70,140}
\usepackage{tikz}
\newcommand{\projecturl}{https://pwp-360.github.io/}
\newcommand{\globeicon}{\begin{tikzpicture}[baseline=-0.4ex, x=1ex, y=1ex]
  \fill[.] (0,0) circle (0.85);
  \begin{scope}[white, line width=0.3pt]
    \draw (0,0) ellipse (0.38 and 0.85);
    \draw (0,-0.85) -- (0,0.85);
    \draw (-0.85,0) -- (0.85,0);
    \draw (-0.75,0.4) -- (0.75,0.4);
    \draw (-0.75,-0.4) -- (0.75,-0.4);
  \end{scope}
\end{tikzpicture}}
\newcommand{\projectlink}[1]{\href{\projecturl}{\textcolor{pwpblue}{\globeicon~#1}}}

\definecolor{pwpblue}{rgb}{0.21,0.49,0.74}
\usepackage[pagebackref,breaklinks,colorlinks,allcolors=pwpblue]{hyperref}

\title{PwP: Panoramas without Panoramas\\
Camera-Controlled $360^\circ$ Video from Any View via Perspective-Only Adaptation}

\author{Louison Lu$^{1*}$ \quad Qi Pan$^{1*}$ \quad Ting-Hsuan Chen$^{1*\ddagger}$ \quad Xinyu Huang$^{2}$ \quad Wenbin He$^{2}$\\
Hengyuan Zhang$^{2}$ \quad Cho-Ying Wu$^{2\S}$ \quad Yue Wang$^{1}$ \quad Liu Ren$^{2}$\\[0.5em]
$^{1}$University of Southern California \quad $^{2}$Bosch Research\\
{\normalsize $^{*}$Equal contribution \quad $^{\ddagger}$Project lead \quad $^{\S}$Project supervisor}\\[0.3em]
{\normalsize\href{\projecturl}{\textcolor{pwpnavy}{\globeicon~\textbf{Project Page}}}}\vspace*{-14pt}
}

\begin{document}
\twocolumn[{%
\renewcommand\twocolumn[1][]{#1}%
\maketitle
\begin{center}
\captionsetup{type=figure}
\includegraphics[width=0.87\textwidth]{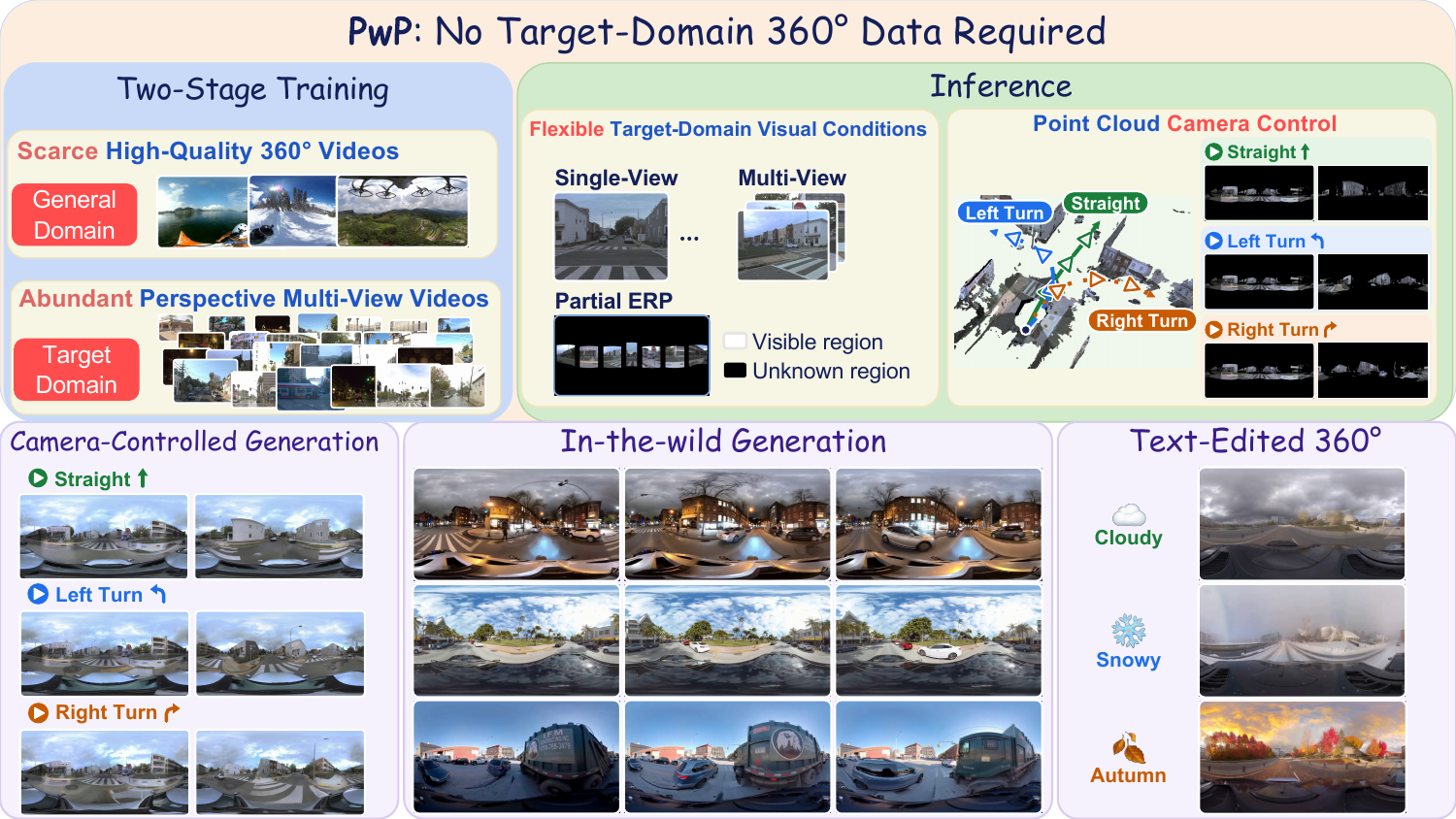}
\captionof{figure}{PwP enables camera-controlled $360^\circ$ video generation
from flexible visual inputs, including single-view,
multi-view, and partial panoramic observations,
with support for text-guided scene editing.
By learning a panoramic prior from general-domain
$360^\circ$ videos and adapting it using only target-domain
perspective videos, PwP requires no target-domain
$360^\circ$ videos for adaptation or inference.}
\label{fig:teaser}
\end{center}%
\vspace{0em}
}]
\begin{abstract}
Though diffusion models can generate $360^\circ$ equirectangular projection (ERP) videos,
adapting them to specific target domains, such as driving scenes, remains challenging due to the scarcity of $360^\circ$ ERP videos in such domains, whereas calibrated perspective multi-view videos are abundant.
We introduce \textbf{PwP},
a two-stage framework for $360^\circ$ video
generation that adapts to a target domain without complete
target-domain panoramas. Stage I learns a panoramic prior from curated
general-domain $360^\circ$ videos and trains the model to generate complete ERP
videos from partial initial observations with camera control. Stage II adapts this prior
with target-domain perspective multi-view videos only.
PwP
accepts diverse initial observations at inference, from a single perspective view to
a full ERP, and generates a full $360^\circ$ ERP video. 
Extensive experiments show that PwP attains the state of the art compared with prior $360^\circ$ video generation on either target-domain or general-domain evaluation with explicit performance gain at nearly all metrics, showing our framework successfully adapts $360^\circ$ generation to the target driving domain using only its perspective videos. Video results are on our \projectlink{project page}.
\end{abstract}

\section{Introduction}
Driven by the growing demand for realistic simulation and spatial
intelligence in autonomous agents, such as self-driving vehicles
that must perceive their entire surroundings, $360^\circ$ panoramic
video generation has emerged as an important research direction~\citep{luo2025beyondframe, wang2024360dvd, tan2025imagine360, ji2025campvg, chen2026pantheon360,wu360anything,zhang2025generating,xia2025panowan}.
The equirectangular projection (ERP) represents the full
$360^\circ\times180^\circ$ field of view (FoV) in a single panoramic frame~\citep{guo2025depth,lee2024odgs,shin2025seam360gs},
providing a unified representation for omnidirectional
world modeling. Compared with perspective multi-view
generation~\citep{wu2025drivescape,jiang2026dive,gao2025magicdrive,zhao2025drivedreamer,cao2025mvgenmaster},
which requires maintaining consistency across different
generated views, views extracted from the same ERP frame share one
representation, simplifying cross-view consistency.

Furthermore, panoramic video generation provides greater
flexibility in camera configurations: a generated $360^\circ$
video can be reprojected into different virtual camera setups
with varying intrinsics, viewing directions, and arrangements of cameras sharing the same center, without
regenerating the video. This is particularly useful for
applications in specific domains like autonomous driving, where simulation must accommodate complex
camera configurations and changing physical sensor layouts can
be costly.

However, adapting $360^\circ$ video generation to specific target domains, such as driving scenes, is challenging because suitable $360^\circ$ ERP videos are usually very scarce for training. 
For example, mainstream simulation frameworks for autonomous driving still generate perspective multi-view videos rather than complete ERP
videos, such as NVIDIA Cosmos-Transfer2.5~\citep{ali2025world},
OmniDreams~\citep{basant2026nvidia}, and other driving video
generation and editing methods~\citep{wang2024driving, zhousmd,
li2024drivingdiffusion,zhu2025scenecrafter,russell2025gaia} due to the wide availability of perspective videos. Their training datasets are commonly captured by
multiple limited-FoV cameras, such as
Argoverse~2~\citep{wilson2023argoverse},
Waymo Open Dataset Perception (Waymo Perception)~\citep{Sun_2020_CVPR}, and
Waymo Open Dataset for End-to-End Driving (Waymo E2E)~\citep{xu2026wod}. These datasets provide around $10^5$--$10^6$ perspective videos after data preparation.

In contrast, although large-scale panoramic datasets such as
360-1M~\citep{wallingford2024scene} contain abundant web videos,
only a small fraction ($\sim 10^2$--$10^3$) of them are high-quality recordings specifically for driving after automatic quality filtering and manual inspection, making it challenging to train a target-domain $360^\circ$ video diffusion model. Meanwhile, the substantially larger volume of perspective videos remains largely unused in prior works~\citep{luo2025beyondframe, wang2024360dvd}. Observing this mismatch, we propose to leverage the target-domain perspective multi-view videos to train a $360^\circ$ video diffusion model without requiring any target-domain $360^\circ$ ERP data.

Naively reprojecting multiple views onto the ERP space leaves unobserved regions and projection artifacts. Prior methods instead generate surround-view multi-camera videos~\citep{wen2024panacea} or stitched street-view panoramic images~\citep{teng2025hallucinating} covering roughly $360^\circ$ yaw angle with a restricted pitch range rather than full ERP, supervised by the corresponding multi-camera observations. However, this may omit important regions such as traffic signs, tall vehicles, or obstacles beneath the ego vehicle. Further, they cannot resample from the full sphere to render a virtual camera with different intrinsics and viewing directions and lose the flexibility.

We introduce Panoramas without Panoramas (\textbf{PwP}; Fig.~\ref{fig:teaser}) to \textbf{eliminate the need for full $360^\circ$ ERP data in the target domain during both adaptation and inference}. In Stage I, we train a camera-controlled $360^\circ$ video diffusion model (360-VDM) on curated general-domain panoramic videos, conditioned on an initial frame, a text prompt, and point-cloud renderings along the camera trajectory~\citep{wang2026pi}. Randomly masking the initial ERP frame while retaining full ERP supervision teaches the model to complete panoramas from diverse partial observations. In Stage II, PwP adapts to the target driving domain using multi-view observations projected into partial ERPs, where seam and vehicle masks exclude unreliable pixels and only the remaining observed regions are used for conditioning and supervision. The model thus learns driving-domain appearance and dynamics while relying on its panoramic prior elsewhere. To our knowledge, PwP is the first to adapt ERP video generation to a target driving domain without full ERP ground truth.

Our main contributions are summarized as follows:
\begin{itemize}
    \item We introduce \emph{PwP}, to our knowledge the first framework
    that adapts camera-controlled $360^\circ$ video generation to a
    target domain using only perspective multi-camera data from that
    domain, eliminating the need for full $360^\circ$ ERP data during
    both adaptation and inference with flexible visual conditioning.
    Extensive evaluations demonstrate its effectiveness.

    \item We train a general-domain 360-VDM that completes
    panoramas from diverse partial observations as a
    foundation for target-domain post-training.

    \item We establish a data preparation pipeline for both stages:
    for Stage~I, it filters noisy 360-1M videos and constructs
    trajectory-aligned point-cloud renderings; for Stage~II, it handles seam
    inconsistencies and truncated vehicles in multi-camera driving
    data with seam and vehicle masks instead of pixel repair.
\end{itemize}

\section{Related Work}
\begin{figure*}[t]
    \centering
    \includegraphics[width=\textwidth,trim={0 11 0 10},clip]{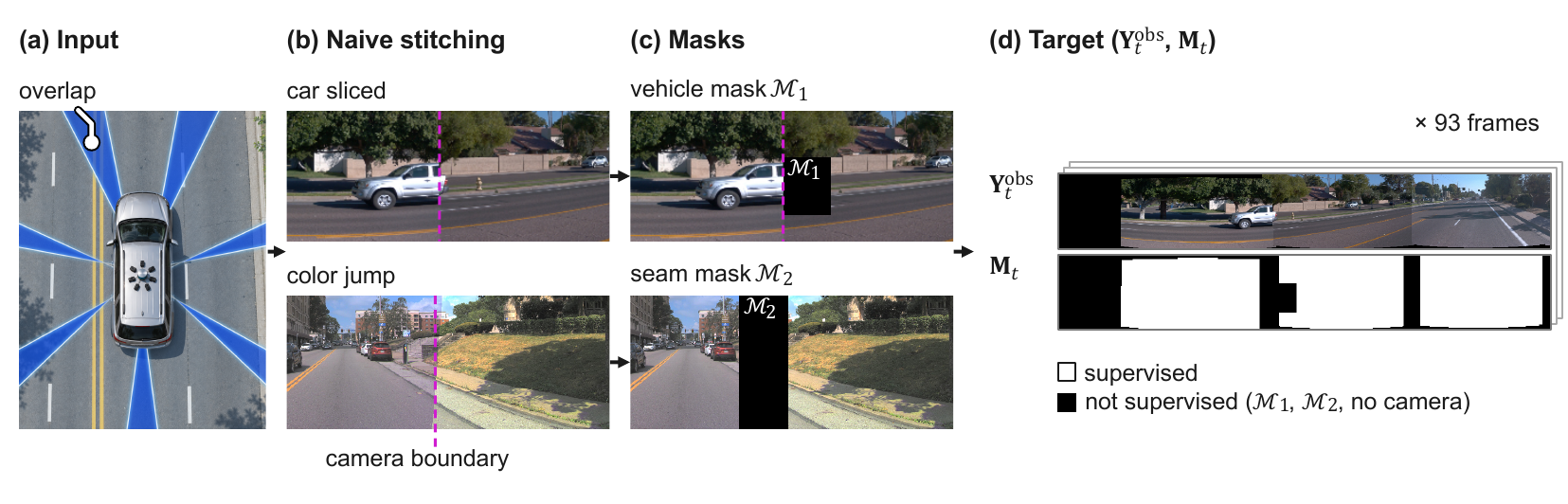}
    \caption{\textbf{Construction of partial panoramic targets.}
    (a) Driving agents widely adopt camera rings whose adjacent views overlap.
    (b)~On one ERP canvas, adjacent cameras may disagree at boundaries:
    a vehicle is sliced (Waymo Perception) and colors jump
    (Argoverse~2).
    (c)~A vehicle mask $\mathcal{M}_{1,t}$ removes regions where the cut vehicle
    should exist; a seam mask $\mathcal{M}_2$ removes the boundary mismatch.
    (d)~The target of the upper example: ERP frame
    $\mathbf{Y}_t^{\mathrm{obs}}$ and validity mask $\mathbf{M}_t$,
    93 frames per clip. Black is excluded from the loss, including
    directions no camera sees; no pixel is repaired.}
    \label{fig:data_pipeline}
\end{figure*}
\textbf{Panoramic Video Generation.}
Recent video diffusion models~\citep{blattmann2023svd,yang2025cogvideox,kong2024hunyuanvideo,wan2025wan,agarwal2025cosmos,ali2025world}
have substantially advanced perspective video synthesis, motivating extensions to panoramic generation. Work on $360^\circ$ image generation explores multi-view diffusion, coupled perspective--panoramic denoising, cubemap representations, and hybrid perspective/panoramic training~\citep{tang2023mvdiffusion,zhang2024panfusion,kalischek2025cubediff,feng2026dit360}. Recent panoramic video methods similarly adapt pretrained video generators to the panoramic domain~\citep{wang2024360dvd,xia2025panowan,fang2025viewpoint}, while another line generates panoramas from narrow-FoV observations using perspective-conditioned architectures or multi-view attention~\citep{tan2025imagine360,xie2025videopanda,li2026cubecomposer,luo2025beyondframe,wu360anything,jiang2026panoworld}. Some adapt to ERP geometry via latitude-weighted losses~\citep{wang2024360dvd,jiang2026panoworld}, latitude-aware positional encoding~\citep{jiang2026panoworld}, or circular padding in the denoiser~\citep{wang2024360dvd,feng2026dit360} or before VAE decoding~\citep{xia2025panowan}.

Existing methods, however, need panoramic videos of each new target domain for training or adaptation, and generally assume a predefined conditioning format such as text~\citep{wang2024360dvd,xia2025panowan,zhang2025generating}, a single perspective image/video~\citep{tan2025imagine360,luo2025beyondframe,xie2025videopanda,li2026cubecomposer,wu360anything,jiang2026panoworld}, or a complete panorama~\citep{li2025fourk4dgen,lu2025genex,zhang2026panflow,wang2025evoworld,chen2026pantheon360}. This does not match driving and robotic systems, where multiple limited-FoV cameras provide arbitrary and often incomplete spherical coverage.

\textbf{Panoramic Training Data and Perspective Supervision.}
Training data remains a major bottleneck. Large-scale web collections such as 360-1M~\citep{wallingford2024scene} contain abundant panoramic videos, but require substantial curation to remove mislabeled perspective or $180^\circ$ content, stereoscopic and fisheye recordings, and static or low-quality clips~\citep{luo2025beyondframe,zhang2026panflow,chen2026pantheon360,xia2025panowan}, and to correct tilted horizons~\citep{feng2026dit360,wu360anything}, and lack camera annotations, so poses must be estimated~\citep{zhang2026panflow,chen2026pantheon360,wu360anything}. Many methods therefore train on relatively small curated datasets~\citep{wang2024360dvd,tan2025imagine360,li2026cubecomposer} or on synthetic environments that provide precise camera trajectories~\citep{lu2025genex,yin2026panoworldx,yang2025matrix3d}, or combine such data with videos captured by dedicated $360^\circ$ cameras~\citep{wang2025evoworld,liu2026omniroam,li2026panoworldreal}. Such capture yields complete panoramas only where a $360^\circ$ camera has been deployed, so complete panoramic videos of a target domain remain costly~\citep{teng2025hallucinating}.

In contrast, domains such as autonomous driving provide large-scale calibrated multi-camera video datasets~\citep{Sun_2020_CVPR,xu2026wod,wilson2023argoverse,caesar2020nuscenes}, which have supported extensive work on driving video generation~\citep{wang2024drivedreamer,gao2024magicdrive,wen2024panacea,gao2024vista,wang2024driving,li2024drivingdiffusion,zhousmd,ali2025world,basant2026nvidia}. These cameras, however, cover only part of the viewing sphere: even rigs spanning $360^\circ$ in azimuth leave the regions above and below unobserved, and adjacent cameras disagree at their boundaries (Fig.~\ref{fig:data_pipeline}). Projecting them onto a panoramic canvas therefore yields incomplete observations rather than panoramic ground truth. For images, prior work combines perspective and panoramic data~\citep{feng2026dit360}, trains street-view panorama generation on images stitched from driving cameras~\citep{teng2025hallucinating}, or learns from corrupted samples~\citep{daras2023ambient}. Video methods that start from partial observations, such as panoramic completion of panning videos~\citep{ma2024vidpanos} or trajectory redirection from occluded point-cloud renders~\citep{yu2025trajectorycrafter}, still supervise with complete videos. \textbf{PwP} instead adapts a prior learned from general panoramic videos using only partially observed target-domain videos, excluding unobserved and inconsistent pixels from the loss rather than repairing them.

\textbf{Camera- and Geometry-Controlled Video Generation.}
\begin{figure*}[t]
    \centering
    \includegraphics[width=\textwidth]{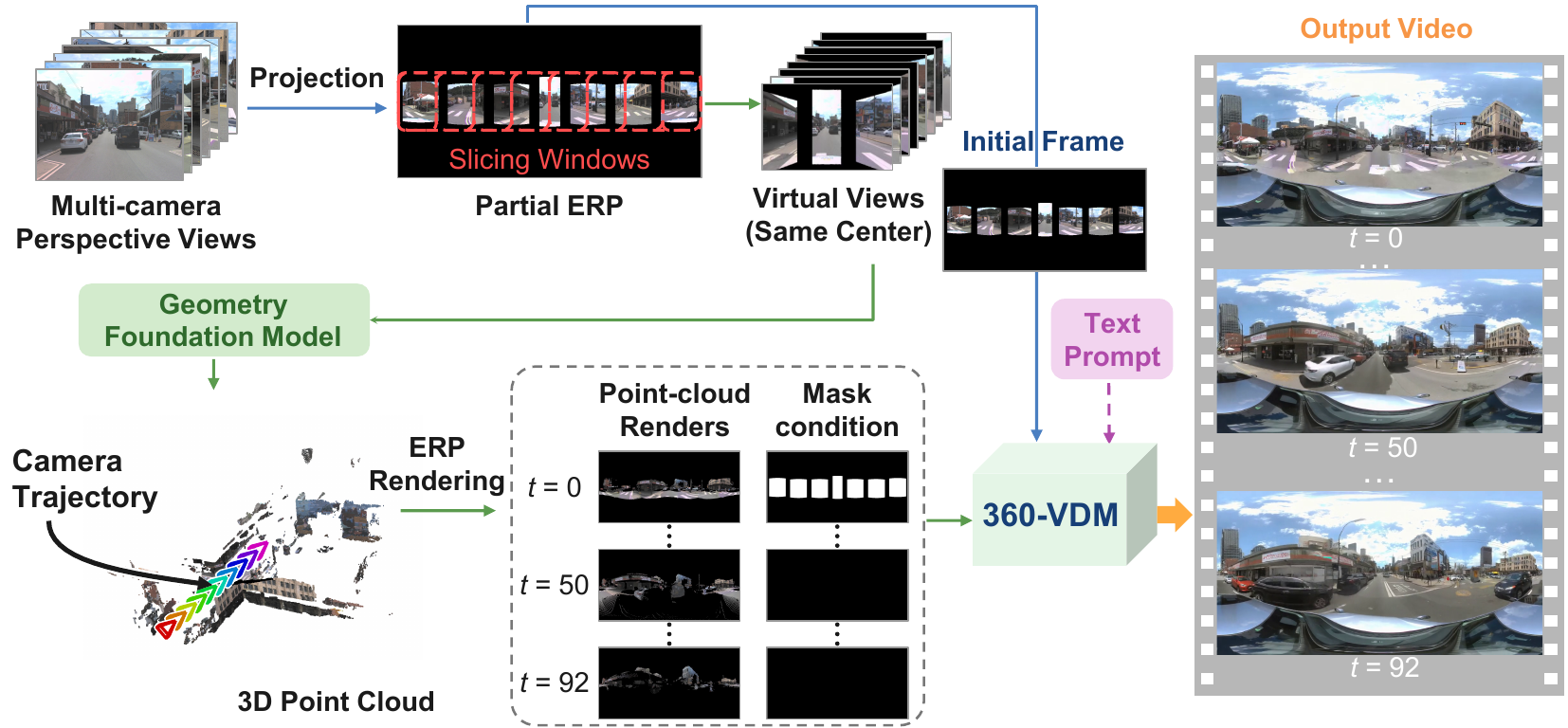}
    \caption{\textbf{Inference pipeline of PwP in the target domain.}
    Multi-camera views are projected into a partial ERP initial frame;
    the mask condition marks kept (white) and generated (black) pixels,
    and all later frames are generated. A point cloud
    from common-center virtual views is rendered along the trajectory
    as ERP geometric control, which, with the text prompt, conditions
    the 360-VDM.}
    \label{fig:overview}
\end{figure*}
Controllable generation typically augments pretrained diffusion models with spatial conditions such as edges, depth, or segmentation~\citep{zhang2023controlnet,alhaija2025cosmostransfer}. Camera control can be provided directly through pose sequences or ray-based embeddings~\citep{wang2024motionctrl,he2025cameractrl,vanhoorick2024gcd,bai2025recammaster}, while geometry-aware methods render reconstructed scene structure along target trajectories to guide synthesis~\citep{ren2025gen3c,yu2025viewcrafter,yu2025trajectorycrafter,huang2025voyager,Yang_2026_CVPR}. Explicit memory improves long-horizon consistency~\citep{li2025vmem,xiao2025worldmem}, and feed-forward geometry models recover scene structure and camera poses from sparse or unposed observations~\citep{wang2024dust3r,wang2025vggt,wang2026pi}. Driving methods similarly condition on LiDAR renderings or structured layouts~\citep{yan2025streetcrafter,wang2025freevs,zhao2025drivedreamer4d}, but generate individual pinhole views rather than the full sphere.

Panoramic methods extend these ideas through spherical pose or ray conditioning~\citep{ji2025campvg,ye2024diffpano,yin2026panoworldx,li2026panoworldreal,liu2026omniroam}, action-conditioned exploration~\citep{lu2025genex}, or optical-flow-based motion control~\citep{zhang2026panflow}, with several works explicitly rendering reconstructed geometry to guide trajectory-controlled generation~\citep{yang2025matrix3d,wang2025evoworld,chen2026pantheon360}. These methods start from text or a complete panorama, first synthesizing the panorama when only a perspective image is given~\citep{lu2025genex,yang2025matrix3d}, and are trained on complete panoramic images or videos. \textbf{PwP} instead constructs geometric guidance from whichever views are observed, ranging from a single perspective view to multiple views or a complete panorama, and uses a panorama-capable prior to synthesize unobserved regions.

\section{Training Data Construction}
\label{sec:data}

Stage I uses general-domain panoramic videos from
360-1M~\citep{wallingford2024scene}, filtered with automatic
quality tests (Appendix~\ref{app:data_curation}).
Stage II uses calibrated perspective multi-view videos from
Argoverse~2~\citep{wilson2023argoverse}, Waymo
Perception~\citep{Sun_2020_CVPR}, and
Waymo E2E~\citep{xu2026wod}, converted into partial ERP
supervision that excludes unreliable pixels
(Fig.~\ref{fig:data_pipeline}). We process
nuScenes~\citep{caesar2020nuscenes} in the same way but reserve
it for evaluation.

\textbf{Reliability masks.}
We project the calibrated multi-camera observations onto a
common ERP canvas using rotation only, without blending, depth
warping, or inpainting (Appendix~\ref{app:multicam_projection}). Because adjacent cameras
differ in optical center, capture time, and exposure, their views
can disagree at the boundaries, producing color seams and
truncated objects (Fig.~\ref{fig:data_pipeline}b).

\textbf{Seam and vehicle masks.}
A seam mask $\mathcal{M}_2$ removes a band around each camera
boundary (Fig.~\ref{fig:data_pipeline}c, bottom), excluding
abrupt color changes and misaligned content. Nearby vehicles
may extend beyond this band because adjacent cameras observe
them from different optical centers, so we use
YOLOv8~\citep{jocher2023yolov8} instance segmentation to build a
vehicle mask $\mathcal{M}_{1,t}$ over regions
where a vehicle cut by a camera boundary would be
replaced by background (Fig.~\ref{fig:data_pipeline}c, top).

\textbf{Partial ERP observations and validity masks.}
Each frame thus provides a partial ERP observation
$\mathbf{Y}_t^{\mathrm{obs}}$ and a binary validity mask
$\mathbf{M}_t$ marking reliable pixels:
\begin{equation}
\mathbf{M}_t(u,v) =
\begin{cases}
1, & \text{if } (u,v) \text{ is observed by a camera}\\
   & \text{and } (u,v) \notin \mathcal{M}_{1,t} \cup \mathcal{M}_2,\\
0, & \text{otherwise}.
\end{cases}
\end{equation}
For a $T$-frame clip, we denote the resulting sequences as
$\mathbf{Y}^{\mathrm{obs}}=\{\mathbf{Y}_t^{\mathrm{obs}}\}_{t=0}^{T-1}$
and $\mathbf{M}=\{\mathbf{M}_t\}_{t=0}^{T-1}$.
We leave unobserved or excluded regions without RGB targets
rather than filling them with synthesized content. The same
procedure applies to all four datasets despite their
different camera layouts (Fig.~\ref{fig:data_multis}).

\section{Method}

\subsection{Overview}
\begin{figure*}[t]
    \centering
    \includegraphics[width=0.9\textwidth,trim={0 9 0 13},clip]{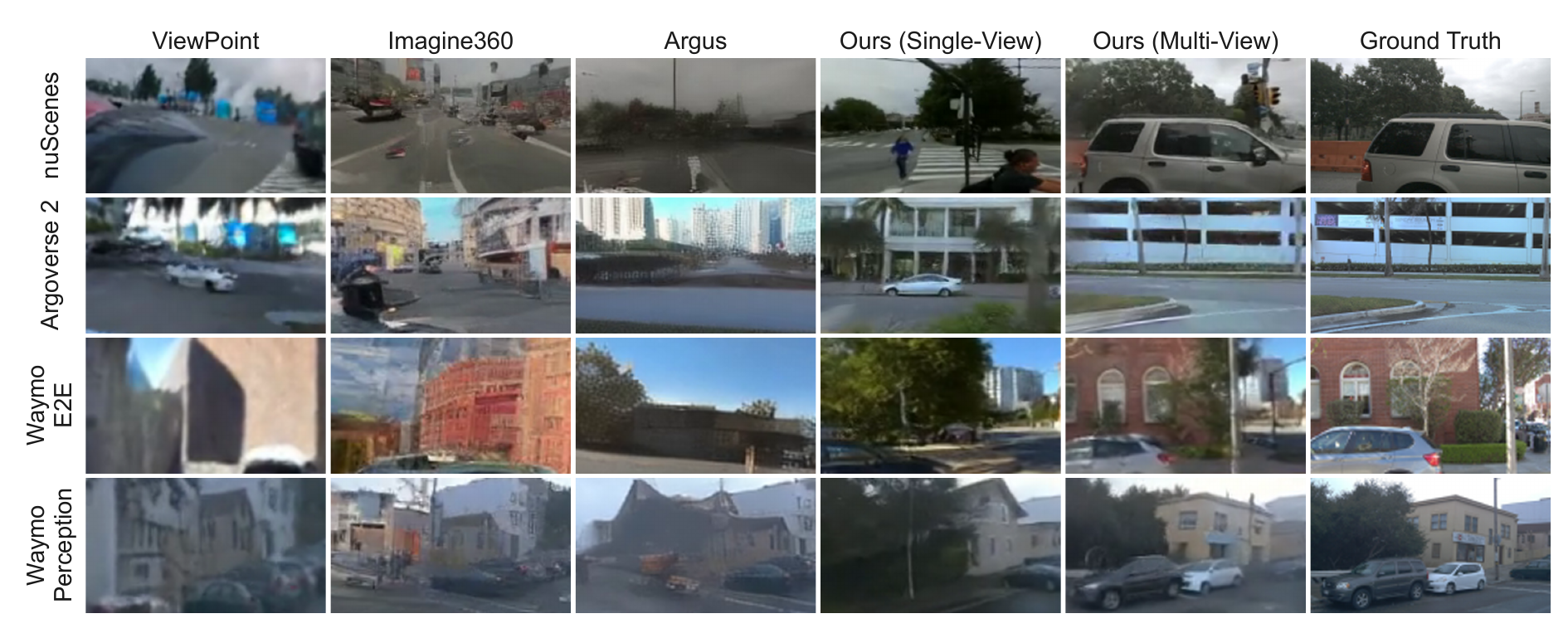}
    \caption{Qualitative comparison with video-to-video (V2V)
    baselines, which accept only a single perspective video.
    With the same single view, the baselines often produce
    blurry or distorted content, whereas Ours (single-view)
    generates sharp and plausible scenes. With multi-view input,
    which only our method supports, Ours (multi-view) closely
    matches the ground truth.}
    \label{fig:baseline_v2v}
\end{figure*}

PwP adapts a pretrained perspective video model in two stages
(Fig.~\ref{fig:overview}). Stage I (Sec.~\ref{sec:stage1}) learns
a camera-controlled 360-VDM
$G_{\theta_0}$ from curated general-domain panoramic videos;
Stage II (Sec.~\ref{sec:adaptation}) adapts it to the target
domain while supervising only reliably observed pixels.

\subsection{Stage I: Panoramic Prior Learning}\label{sec:stage1}

Given a panoramic training video
$\mathbf{Y}=\{\mathbf{Y}_t\}_{t=0}^{T-1}$ from the curated
360-1M data (Sec.~\ref{sec:data}), we fine-tune the pretrained
diffusion transformer (DiT)-based video model to generate the
complete ERP video conditioned on an initial visual
observation, a text prompt, and a geometric camera control
sequence. Because $\mathbf{Y}$ is complete, the initial
observation can be masked freely while every pixel remains
supervised.

\textbf{Geometric camera control.}
Pi3~\citep{wang2026pi} reconstructs a point cloud from
perspective views of the initial frame, which is rendered along
a camera trajectory onto the ERP canvas as the geometric control
$\mathbf{C}=\{\mathbf{C}_t\}_{t=0}^{T-1}$. During training,
the trajectory is estimated from the training video itself;
at inference, it can be specified freely, so the same scene
geometry supports different camera motions. Because the point
cloud is reconstructed from the initial frame only,
$\mathbf{C}$ conveys the static scene layout and the camera
motion, while the model generates the remaining content and
the scene dynamics (Appendix~\ref{app:geometry_control}).

\textbf{Masked conditioning.}
To expose the model to incomplete visual observations, we
sample a new spatial mask $\mathbf{M}^{\mathrm{prior}}$ for each
training sequence from a pool of observation patterns, from an
almost empty observation to the complete panorama, and apply it
to both conditioning inputs. The initial visual
condition becomes
$\mathbf{I}_0^{\mathrm{prior}}=\mathbf{M}^{\mathrm{prior}}\odot\mathbf{Y}_0$,
where $\odot$ denotes element-wise multiplication,
and in every frame the regions of $\mathbf{C}$ outside
$\mathbf{M}^{\mathrm{prior}}$ are removed. The complete video
$\mathbf{Y}$ remains the training target, so the masked
directions, which carry neither appearance nor geometry, must be
synthesized from the visible content and the text prompt
(mask families in Appendix~\ref{app:stage1_masks}).

\textbf{Spherical geometry of ERP.}
A pretrained video generator treats an ERP frame as a planar
image. Following prior panoramic
generators~\citep{wang2024360dvd,xia2025panowan,feng2026dit360,jiang2026panoworld},
we adopt two components in both Stage I and Stage II: a
\emph{spherical area-weighted} rectified-flow loss, in which each
latent row is weighted by the cosine of its latitude~\citep{wang2024360dvd,jiang2026panoworld},
and \emph{seam handling}, which makes the left and right borders
neighbors through circular padding in the video
VAE~\citep{wang2024360dvd,feng2026dit360,xia2025panowan} and a
spherical positional encoding related to that of~\citet{jiang2026panoworld}.
Details and an ablation are in
Appendix~\ref{app:spherical}.

\textbf{Training objective.}
Following rectified flow~\citep{liu2023rectifiedflow}, the
target video is encoded by the pretrained video VAE
$\mathcal{E}$ as $\mathbf{x}$; we sample Gaussian noise
$\boldsymbol{\epsilon}\sim\mathcal{N}(\mathbf{0},\mathbf{I})$ and
$s\in[0,1]$, and set
$\mathbf{x}_s=s\boldsymbol{\epsilon}+(1-s)\mathbf{x}$ and
$\mathbf{v}^{*}=\boldsymbol{\epsilon}-\mathbf{x}$. Given
conditioning $\mathbf{c}=(\mathbf{I}_0,\mathbf{C},\mathbf{p})$
with text prompt $\mathbf{p}$, the model predicts
$\mathbf{v}_{\theta}(\mathbf{x}_s,s;\mathbf{c})$ and is trained with
\begingroup\small
\begin{equation}
\mathcal{L}
=
\mathbb{E}
\left[
w(s)
\frac{
\sum_{c,\tau,i,j}
A_{i}\,G_{\tau,i,j}
\left(
v_{\theta,c,\tau,i,j}
-
v^{*}_{c,\tau,i,j}
\right)^2
}{
C_z
\sum_{\tau,i,j}
A_{i}\,G_{\tau,i,j}
}
\right],
\end{equation}
\endgroup
where $(\tau,i,j)$ ranges over the spatiotemporal latent grid,
$C_z$ is the number of latent channels, $A_i=\cos\phi_i$ is the
area weight of latent row $i$ at latitude $\phi_i$, $w(s)$ is the
time weighting of the pretrained generator, and $G$ is a latent
validity mask. In Stage I, $\mathbf{x}=\mathcal{E}(\mathbf{Y})$,
$\mathbf{I}_0=\mathbf{I}_0^{\mathrm{prior}}$, and $G\equiv1$, since
every pixel is supervised.

\begin{table*}[t]
\centering
\caption{
Quantitative comparison with external baselines.
Input denotes the RGB conditioning of each method:
SV, MV, and FV denote single-view, multi-view, and full-view;
video = all frames of the view, frame = the first frame only.
\textbf{Bold} and \underline{underlined} values denote the best and
second-best results within each evaluation setting.
}
\label{tab:quant_main}

\footnotesize
\setlength{\tabcolsep}{3pt}
\renewcommand{\arraystretch}{1.02}
\begin{tabularx}{\textwidth}{@{}lll*{6}{>{\raggedleft\arraybackslash}X}@{}}
\toprule
Evaluation & Method & Input
& PSNR $\uparrow$
& SSIM $\uparrow$
& LPIPS $\downarrow$
& FVD $\downarrow$
& FID $\downarrow$
& Q-Align $\uparrow$ \\
\midrule

\multirow[t]{5}{*}{\begin{tabular}[t]{@{}l@{}}Waymo + Argoverse 2\\(target domain)\end{tabular}}
& Argus~\citep{luo2025beyondframe} & SV video
& 11.61 & 0.268 & 0.573 & 585.30 & 73.57 & 0.273 \\

& ViewPoint~\citep{fang2025viewpoint} & SV video
& 9.40 & 0.175 & 0.701 & 1209.48 & 124.08 & 0.191 \\

& Imagine360~\citep{tan2025imagine360} & SV video
& 10.41 & 0.206 & 0.609 & 1002.28 & 92.23 & 0.308 \\

\rowcolor{pwprow}& PwP & SV frame
& \underline{16.72}
& \underline{0.476}
& \underline{0.319}
& \underline{417.14}
& \underline{64.18}
& \underline{0.379} \\

\rowcolor{pwprow}& PwP & MV frame
& \textbf{19.67}
& \textbf{0.549}
& \textbf{0.294}
& \textbf{256.02}
& \textbf{58.96}
& \textbf{0.387} \\

\midrule

\multirow[t]{5}{*}{\begin{tabular}[t]{@{}l@{}}nuScenes\\(cross-dataset)\end{tabular}}
& Argus~\citep{luo2025beyondframe} & SV video
& 11.51 & 0.288 & 0.575 & 985.82 & 104.68 & 0.252 \\

& ViewPoint~\citep{fang2025viewpoint} & SV video
& 9.85 & 0.222 & 0.692 & 1530.29 & 147.28 & 0.180 \\

& Imagine360~\citep{tan2025imagine360} & SV video
& 11.58 & 0.217 & 0.587 & 1062.69 & 92.66 & 0.296 \\

\rowcolor{pwprow}& PwP & SV frame
& \underline{17.12}
& \underline{0.425}
& \underline{0.384}
& \underline{526.59}
& \underline{60.46}
& \underline{0.371} \\

\rowcolor{pwprow}& PwP & MV frame
& \textbf{18.49}
& \textbf{0.494}
& \textbf{0.315}
& \textbf{303.83}
& \textbf{55.84}
& \textbf{0.385} \\

\midrule

\multirow[t]{4}{*}{\begin{tabular}[t]{@{}l@{}}360-1M\\(driving scenes,\\full-view)\end{tabular}}
& GenEx~\citep{lu2025genex} & FV frame
& \underline{14.82} & \underline{0.554} & \underline{0.438} & 2042.18 & 74.99 & \underline{0.306} \\

& EvoWorld~\citep{wang2025evoworld} & FV frame
& 14.16 & 0.545 & 0.477 & 1955.93 & 90.83 & 0.288 \\

& OmniRoam~\citep{liu2026omniroam} & FV frame
& 14.21 & 0.534 & 0.441 & \underline{1952.53} & \underline{62.51} & 0.261 \\

\rowcolor{pwprow}& PwP & FV frame
& \textbf{17.22}
& \textbf{0.590}
& \textbf{0.268}
& \textbf{521.60}
& \textbf{32.54}
& \textbf{0.435} \\

\midrule

\multirow[t]{4}{*}{\begin{tabular}[t]{@{}l@{}}360-1M\\(general scenes,\\single-view)\end{tabular}}
& Argus~\citep{luo2025beyondframe} & SV video
& \underline{11.85} & \underline{0.340} & \underline{0.527} & \underline{587.45} & 67.11 & 0.246 \\

& ViewPoint~\citep{fang2025viewpoint} & SV video
& 10.62 & 0.287 & 0.627 & 1207.00 & 114.92 & 0.148 \\

& Imagine360~\citep{tan2025imagine360} & SV video
& 11.62 & 0.305 & 0.542 & 751.44 & \underline{63.38} & \underline{0.280} \\

\rowcolor{pwprow}& PwP & SV frame
& \textbf{15.31}
& \textbf{0.441}
& \textbf{0.347}
& \textbf{454.35}
& \textbf{56.33}
& \textbf{0.456} \\

\midrule

\multirow[t]{4}{*}{\begin{tabular}[t]{@{}l@{}}360-1M\\(general scenes,\\full-view)\end{tabular}}
& GenEx~\citep{lu2025genex} & FV frame
& \underline{15.10} & 0.512 & 0.458 & 2131.76 & 90.79 & \underline{0.282} \\

& EvoWorld~\citep{wang2025evoworld} & FV frame
& 14.43 & \underline{0.519} & 0.516 & 2416.75 & 123.98 & 0.267 \\

& OmniRoam~\citep{liu2026omniroam} & FV frame
& 13.87 & 0.476 & \underline{0.449} & \underline{1648.51} & \underline{78.98} & 0.238 \\

\rowcolor{pwprow}& PwP & FV frame
& \textbf{16.23}
& \textbf{0.529}
& \textbf{0.316}
& \textbf{700.58}
& \textbf{50.11}
& \textbf{0.494} \\

\bottomrule
\end{tabularx}
\end{table*}
\subsection{Stage II: Perspective-Only Target-Domain Adaptation}
\label{sec:adaptation}

Stage II starts from $G_{\theta_0}$ and trains on the partial
ERP observation $\mathbf{Y}^{\mathrm{obs}}$ and validity mask
$\mathbf{M}$ of each target-domain clip (Sec.~\ref{sec:data}).
It keeps the Stage-I architecture and supervises only reliably
observed regions, so the model learns the target
domain from these regions while unobserved regions rely on the
Stage-I prior.

\textbf{Observed-region supervision.}
As defined in Sec.~\ref{sec:data}, regions where
$\mathbf{M}=0$ do not contain reliable RGB ground truth. We
therefore construct
$\widetilde{\mathbf{Y}}=\mathbf{M}\odot\mathbf{Y}^{\mathrm{obs}}$ and
$\mathbf{I}_0^{\mathrm{obs}}=\mathbf{M}_0\odot\mathbf{Y}_0^{\mathrm{obs}}$,
where $\mathbf{M}$ is broadcast across RGB channels. We encode the
masked video with the pretrained video VAE as
$\mathbf{x}=\mathcal{E}(\widetilde{\mathbf{Y}})$, while
retaining $\mathbf{M}$ separately to determine valid latent
supervision.

Unlike in Stage I, the geometric control $\mathbf{C}$ is not
masked by $\mathbf{M}$. Since $\mathbf{C}$ is rendered from a
point cloud reconstructed only from the observed camera views,
it contains no geometry from unobserved directions; masking it
by $\mathbf{M}$ would only remove geometry in observed regions
that are excluded from RGB supervision, such as the seam bands.

\textbf{Valid-region objective.}
Because the VAE aggregates pixels spatially and temporally, we
convert $\mathbf{M}$ to the latent mask $G$ by slightly
expanding the invalid regions in space and time and
max-pooling to the latent resolution, so that a latent
location is supervised only if all pixels in its block are
valid (Appendix~\ref{app:latent_mask}). Stage II
minimizes $\mathcal{L}$ with $\mathbf{x}=\mathcal{E}(\widetilde{\mathbf{Y}})$,
$\mathbf{I}_0=\mathbf{I}_0^{\mathrm{obs}}$, and this $G$, from
$\theta_0$, yielding the adapted parameters $\theta^{*}$.

\subsection{Flexible Inference}

PwP supports flexible visual conditioning at inference time.
The initial observation may be a single perspective view,
multiple perspective views, a partial ERP, or a complete ERP,
and is mapped to the common ERP representation to form
$\mathbf{I}_0^{\mathrm{obs}}$. A binary mask condition marks the
observed pixels of $\mathbf{I}_0^{\mathrm{obs}}$, which are kept,
while all other pixels and all subsequent frames are generated
(Fig.~\ref{fig:overview}). As in training, Pi3 reconstructs
a point cloud from the observed views, which is rendered along
a freely specified camera trajectory to form the geometric
control sequence $\mathbf{C}$.
The adapted model then generates the complete ERP video as
$\hat{\mathbf{Y}}
= G_{\theta^{*}}(\mathbf{I}_0^{\mathrm{obs}}, \mathbf{C}, \mathbf{p})$,
where $\mathbf{p}$ is the text prompt.
Thus, the same model supports different amounts of initial
visual coverage and different prescribed camera trajectories
(Fig.~\ref{fig:teaser} and the videos on the \projectlink{project page}). Since
generation is also conditioned on the text prompt, editing the
prompt changes scene content, such as the sky or individual
objects, while the geometric control preserves the layout
(Fig.~\ref{fig:teaser}).

\section{Experiments}
\begin{table}[t]
\centering
\caption{
Ablation of panoramic initialization and target-domain adaptation.
\textbf{Bold} denotes the best result per metric and setting.
}
\label{tab:ablation_main}

\scriptsize
\setlength{\tabcolsep}{2.4pt}
\renewcommand{\arraystretch}{1.02}
\resizebox{\columnwidth}{!}{%
\begin{tabular}{lrrrrrr}
\toprule
Method
& PSNR $\uparrow$
& SSIM $\uparrow$
& LPIPS $\downarrow$
& FVD $\downarrow$
& FID $\downarrow$
& Q-Align $\uparrow$ \\
\midrule
\rowcolor{grouprow}\multicolumn{7}{l}{\textit{Waymo + Argoverse 2 (target domain)}} \\
Cosmos~\citep{ali2025world}
& 13.42 & 0.327 & 0.454 & 729.27 & 116.07 & 0.372 \\
PwP$^{\dagger}$
& 16.54 & 0.450 & 0.349 & 272.51 & 60.45 & 0.386 \\
PwP$^{\ddagger}$
& 15.80 & 0.429 & 0.366 & 345.37 & 70.35 & 0.359 \\
\rowcolor{pwprow}PwP (single-view)
& 16.72 & 0.476 & 0.319 & 417.14 & 64.18 & 0.379 \\
\rowcolor{pwprow}PwP (multi-view)
& \textbf{19.67} & \textbf{0.549} & \textbf{0.294}
& \textbf{256.02} & \textbf{58.96} & \textbf{0.387} \\
\midrule
\rowcolor{grouprow}\multicolumn{7}{l}{\textit{nuScenes (cross-dataset)}} \\
Cosmos~\citep{ali2025world}
& 14.40 & 0.400 & 0.487 & 609.74 & 94.07 & 0.348 \\
PwP$^{\dagger}$
& 16.67 & 0.406 & 0.392 & 370.15 & 61.10 & 0.381 \\
PwP$^{\ddagger}$
& 15.71 & 0.397 & 0.412 & 343.58 & 65.20 & 0.366 \\
\rowcolor{pwprow}PwP (single-view)
& 17.12 & 0.425 & 0.384 & 526.59 & 60.46 & 0.371 \\
\rowcolor{pwprow}PwP (multi-view)
& \textbf{18.49} & \textbf{0.494} & \textbf{0.315}
& \textbf{303.83} & \textbf{55.84} & \textbf{0.385} \\
\midrule
\rowcolor{grouprow}\multicolumn{7}{l}{\textit{360-1M (driving scenes, full-view)}} \\
Cosmos~\citep{ali2025world}
& 14.31 & 0.497 & 0.443 & 1090.28 & 90.96 & 0.381 \\
PwP$^{\dagger}$
& \textbf{17.31} & 0.587 & 0.271
& \textbf{497.00} & \textbf{31.41} & \textbf{0.436} \\
PwP$^{\ddagger}$
& 17.10 & \textbf{0.603} & 0.289 & 926.41 & 44.13 & 0.408 \\
\rowcolor{pwprow}PwP
& 17.22 & 0.590 & \textbf{0.268} & 521.60 & 32.54 & 0.435 \\
\midrule
\rowcolor{grouprow}\multicolumn{7}{l}{\textit{360-1M (general scenes, full-view)}} \\
Cosmos~\citep{ali2025world}
& 15.23 & 0.496 & 0.384 & 1118.86 & 81.94 & 0.430 \\
PwP$^{\dagger}$
& \textbf{16.31} & 0.520 & 0.323 & 717.43 & 51.25 & \textbf{0.500} \\
PwP$^{\ddagger}$
& 15.97 & 0.521 & 0.333 & 915.08 & 56.96 & 0.450 \\
\rowcolor{pwprow}PwP
& 16.23 & \textbf{0.529} & \textbf{0.316}
& \textbf{700.58} & \textbf{50.11} & 0.494 \\
\bottomrule
\end{tabular}%
}
\end{table}

\textbf{Evaluation protocols.}
We evaluate on four test sets of 50 93-frame sequences each.
\textbf{Waymo + Argoverse 2} contains scenes held out from
Stage-II training, drawn from Waymo E2E~\citep{xu2026wod}, Waymo
Perception~\citep{Sun_2020_CVPR}, and
Argoverse~2~\citep{wilson2023argoverse}, and evaluates adaptation
to the target domain. \textbf{nuScenes}~\citep{caesar2020nuscenes}
is excluded from Stage-II training and evaluates cross-dataset
generalization. \textbf{360-1M (driving scenes)} consists of
held-out panoramic driving clips from 360-1M~\citep{wallingford2024scene}
that are unseen during training; with complete ERP references,
it measures whether Stage~II preserves the Stage-I panoramic prior.
\textbf{360-1M (general scenes)} consists of held-out 360-1M
videos of diverse non-driving scenes and evaluates generation
beyond driving. Three input settings differ in which views are
given. Two of them are partial observations: \textbf{single-view}
gives only the center camera, i.e., the camera mapped to the ERP
center (on 360-1M, a $64.6^\circ\times39.1^\circ$ perspective
view at the ERP center), and \textbf{multi-view} gives all cameras,
which still leave parts of the sphere unobserved;
\textbf{full-view} gives the complete ERP first frame.
The two driving datasets are evaluated under single-view and
multi-view, 360-1M (driving scenes) under full-view, and 360-1M
(general scenes) under single-view and full-view.

\textbf{Implementation.}
PwP is initialized from the pretrained
Cosmos-Transfer2.5-2B~\citep{ali2025world} and trained
sequentially through Stages I and II (Appendix~\ref{app:training}). All reported PwP
outputs are 93-frame ERP videos at $1024\times512$, each
generated in a single chunk. Resolution is a bottleneck in
$360^\circ$ generation, as each view occupies only a small fraction
of the ERP frame. Prior
generators~\citep{luo2025beyondframe,tan2025imagine360} rely on
perspective-trained video SR, which can reintroduce ERP
seams~\citep{wu360anything} or lack detail~\citep{li2026cubecomposer}.
We instead fine-tune STCDiT~\citep{chen2025stcdit} on 4K
$360^\circ$ videos to upscale our outputs to 4K, reaching
34.89\,dB PSNR on held-out 4K panoramas vs.\ 29.65\,dB zero-shot
(Appendix~\ref{app:sr}); SR is not applied to any
reported result.
For evaluation, the trajectory is estimated with
Pi3~\citep{wang2026pi} from each reference video. PwP observes
only the first frame, and its geometric control is reconstructed
from the observed views of this frame.
We compare with two groups of baselines
(Table~\ref{tab:quant_main}). Image-to-video (I2V) baselines,
GenEx~\citep{lu2025genex}, EvoWorld~\citep{wang2025evoworld},
and OmniRoam~\citep{liu2026omniroam}, receive the same
full-view first frame and trajectory (converted to their
native formats); as they require a complete panorama, they
are evaluated only on 360-1M. Video-to-video (V2V) baselines,
Argus~\citep{luo2025beyondframe}, ViewPoint~\citep{fang2025viewpoint},
and Imagine360~\citep{tan2025imagine360}, receive the complete
ground-truth video of the single view. Since they accept only
one view, on the driving datasets we also report PwP under
multi-view.

\textbf{Metrics.}
We report PSNR, SSIM~\citep{wang2004ssim},
LPIPS~\citep{zhang2018lpips},
FID~\citep{heusel2017fid},
FVD~\citep{unterthiner2019fvd}, and
Q-Align~\citep{wu2024qalign}.
On the driving datasets, where complete panoramic ground truth
is unavailable, each generated ERP frame is projected into the
ground-truth camera views using the dataset calibration;
PSNR, SSIM, and LPIPS are computed over valid overlapping
regions and FID and FVD on the perspective views. On 360-1M,
metrics are computed on the complete ERP videos. The Q-Align
protocol is given in Appendix~\ref{app:qalign}.

\subsection{Main Results}

\textbf{Comparison with external baselines.}
Under single-view (Table~\ref{tab:quant_main}), the most partial
observation, PwP outperforms the V2V
baselines on all metrics in all three evaluations, although
they observe the complete video of the input view while PwP
observes only its first frame. Multi-view input, unavailable to the V2V
baselines, further improves most metrics.
Under full-view, PwP achieves the best result on every
metric on both 360-1M test sets.

\textbf{Camera trajectory accuracy.}
On 360-1M (driving scenes), trajectories of all generated and
reference videos are re-estimated with one Pi3 pipeline at 25
shared time steps. PwP achieves the lowest mean error on
every metric (Table~\ref{tab:camera_pose}), including clearly lower translation errors than
OmniRoam, which conditions on camera translation
only~\citep{liu2026omniroam} and thus cannot follow rotations
(Appendix~\ref{app:camera_accuracy}).
\begin{table}[t]
\centering
\caption{
Camera trajectory accuracy on 360-1M (driving scenes, full-view, 50 sequences).
All methods, including the reference videos, are evaluated on the same 25 time steps
and posed with Pi3~\citep{wang2026pi} under an identical pipeline.
Translation errors are reported in \% of the reference path length; RPE uses steps of
$\delta$ evaluated frames. Values are means over sequences;
lower is better for all metrics.
\textbf{Bold} denotes the best result.
}
\label{tab:camera_pose}

\footnotesize
\setlength{\tabcolsep}{3pt}
\renewcommand{\arraystretch}{1.02}
\begin{tabularx}{\columnwidth}{@{}l*{2}{>{\raggedleft\arraybackslash}X}>{\columncolor{pwprow}\raggedleft\arraybackslash}X@{}}
\toprule
Metric & EvoWorld~\citep{wang2025evoworld} & OmniRoam~\citep{liu2026omniroam} & PwP \\
\midrule
RotErr ($^\circ$)
& 7.22 & 2.64 & \textbf{1.01} \\
TransErr (\%)
& 21.71 & 5.17 & \textbf{2.09} \\
ATE (\%)
& 10.11 & 2.04 & \textbf{1.33} \\
RPE-t$_{\delta=1}$ (\%)
& 3.59 & 1.50 & \textbf{0.85} \\
RPE-r$_{\delta=1}$ ($^\circ$)
& 1.02 & 0.36 & \textbf{0.24} \\
RPE-t$_{\delta=8}$ (\%)
& 17.13 & 4.56 & \textbf{2.28} \\
RPE-r$_{\delta=8}$ ($^\circ$)
& 3.72 & 1.82 & \textbf{0.71} \\
CamMC
& 7.58 & 2.26 & \textbf{0.86} \\
\bottomrule
\end{tabularx}
\end{table}

\begin{figure*}[t]
    \centering
    \includegraphics[width=0.9\textwidth,trim={0 6 0 10},clip]{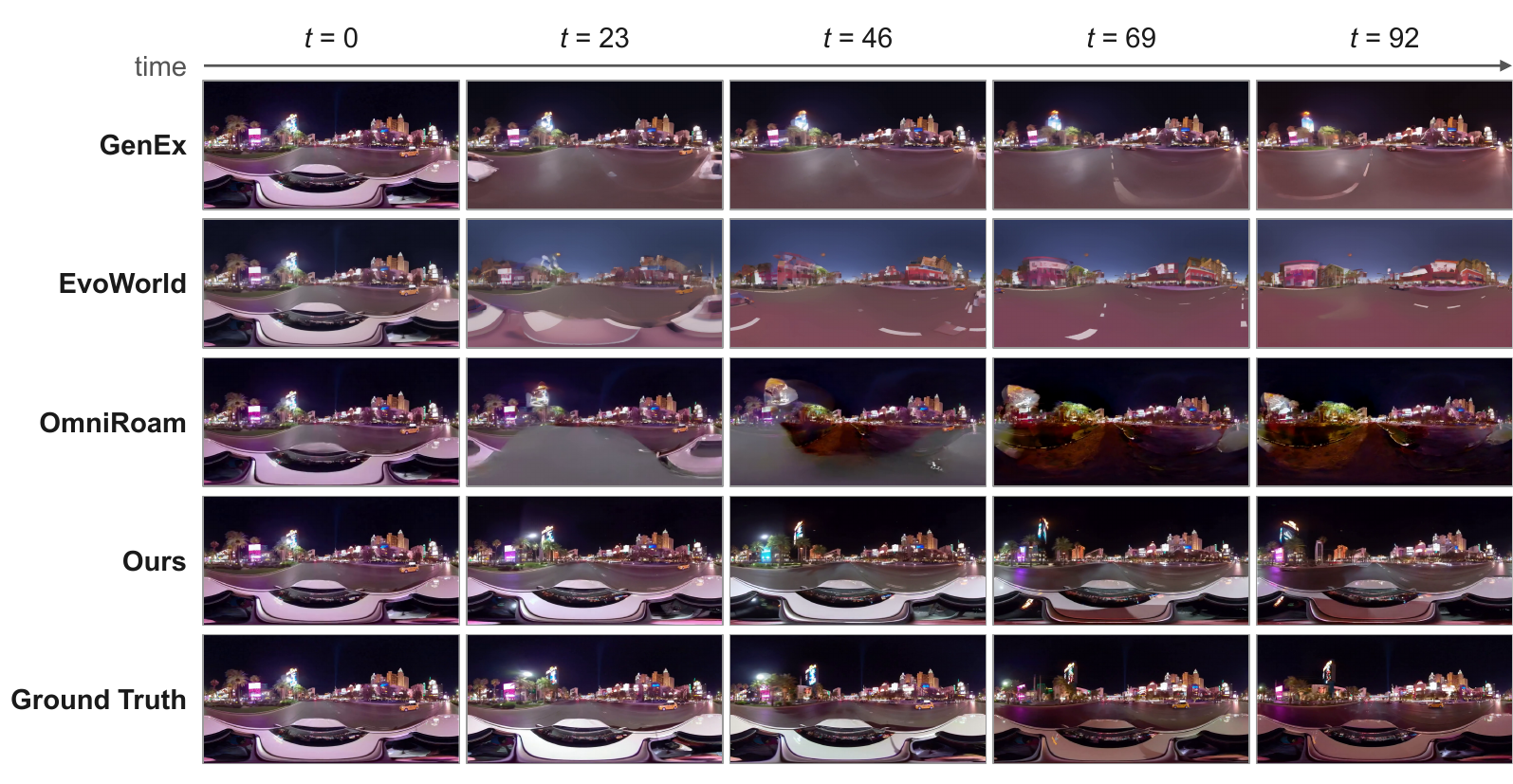}
    \caption{Qualitative comparison with image-to-video (I2V)
    baselines under full-view input; $t$ is the frame index of
    the reference video. As the video progresses, GenEx loses
    the scene structure, EvoWorld gradually loses
    photorealism, and OmniRoam develops severe artifacts,
    whereas Ours preserves the appearance and layout of the
    scene.}
    \label{fig:baseline_i2v}
\end{figure*}

In the V2V comparison of Fig.~\ref{fig:baseline_v2v}, most of
the panorama must be synthesized under single-view; the baselines often produce blurry or distorted
content, whereas PwP generates sharp and structurally plausible
scenes. With multi-view input, which only PwP supports, PwP closely
reproduces the layout, buildings, and vehicles of the ground truth.
Figure~\ref{fig:baseline_i2v} shows that the I2V baselines degrade
as the video progresses, whereas PwP preserves the scene.

\subsection{Ablation Studies}
\label{sec:ablation}

\textbf{Effect of panoramic initialization and adaptation.}
Table~\ref{tab:ablation_main} compares the pretrained
Cosmos-Transfer2.5-2B checkpoint without further training (Cosmos)
with three training configurations initialized from it:
PwP$^{\dagger}$, trained with
Stage I only; PwP$^{\ddagger}$, trained with Stage II only; and
the full PwP model, trained with Stage I followed by
Stage II. PwP$^{\ddagger}$ uses the same target-domain training
data and objective as PwP but skips Stage I. On the two driving
datasets, all variants use multi-view input and the table
additionally reports PwP under single-view; on 360-1M, all
use full-view input.

Stage I turns the perspective model into a panoramic generator:
PwP$^{\dagger}$ consistently improves over the Cosmos checkpoint in all
four settings, both under multi-view input, where unobserved
directions must be outpainted, and under full-view input.
Stage I is also necessary in the target domain: PwP$^{\ddagger}$
improves over the Cosmos checkpoint on several metrics but remains below
PwP$^{\dagger}$ on nearly all metrics on Waymo + Argoverse 2 and
nuScenes. Without panoramic initialization, it generates large black,
uninformative regions outside the initial-frame observations, whereas
PwP synthesizes scene content there
(Fig.~\ref{fig:ablation_nuscenes}).

Stage II adapts the model to multi-camera driving observations:
PwP (multi-view) substantially improves over PwP$^{\dagger}$, most
notably in PSNR, SSIM, and LPIPS, and achieves the best results across
all metrics on both Waymo + Argoverse 2 and nuScenes, which is
excluded from Stage-II training and differs in camera configuration
from the Stage-II training data.
Even under single-view, PwP performs comparably to the
multi-view PwP$^{\dagger}$ on most metrics.
On 360-1M, PwP remains comparable to PwP$^{\dagger}$ on both
driving and general scenes, indicating that Stage II preserves the
panoramic prior learned in Stage I rather than overwriting it.

\section{Conclusion}
We presented \emph{PwP}, a camera-controlled $360^\circ$ video generation framework that adapts to a target domain using only perspective multi-camera data, without requiring complete panoramic observations during adaptation or inference. Built upon a general-domain $360^\circ$ foundation model trained on curated panoramic data, PwP completes panoramas from diverse partial observations, ranging from a single perspective view to multiple views or a complete panorama. By constructing partial panoramic supervision from multi-camera observations and supervising only reliably observed regions, PwP bridges the gap between perspective-only training data and panoramic video generation. Experiments demonstrate improved generation quality over the general-domain model and evaluated perspective-conditioned baselines on held-out driving sequences and unseen nuScenes data, while the panoramic prior is largely preserved on held-out 360-1M panoramas. These results highlight the potential of leveraging abundant perspective data to develop domain-adapted panoramic world models.

\textbf{Limitations.}
Driving camera rigs provide incomplete spherical coverage,
leaving some regions without direct target-domain
supervision during Stage II. Generation in these regions
relies primarily on the panoramic prior learned
in Stage I and may be less reliable when target-domain
content differs substantially from general-domain panoramas.

{
    \small
    \bibliographystyle{ieeenat_fullname}
    \bibliography{main}
}

\appendix
\setcounter{dbltopnumber}{1}
\makeatletter
\setlength{\@dblfptop}{0pt}
\setlength{\@dblfpsep}{12pt plus 2pt}
\setlength{\@fptop}{0pt}
\setlength{\@fpsep}{12pt plus 2pt}
\makeatother
\twocolumn[\centering\Large\textbf{\thetitle}\\\vspace{0.5em}Appendix\\\vspace{1.0em}]

\noindent\fbox{\parbox{\dimexpr\linewidth-2\fboxsep-2\fboxrule}{
\textbf{Video results are on our} \projectlink{project page}.}}

\section{Data Construction Details}

\subsection{Panoramic Video Curation}
\label{app:data_curation}

\begin{figure*}[t]
    \centering
    \includegraphics[width=\textwidth]{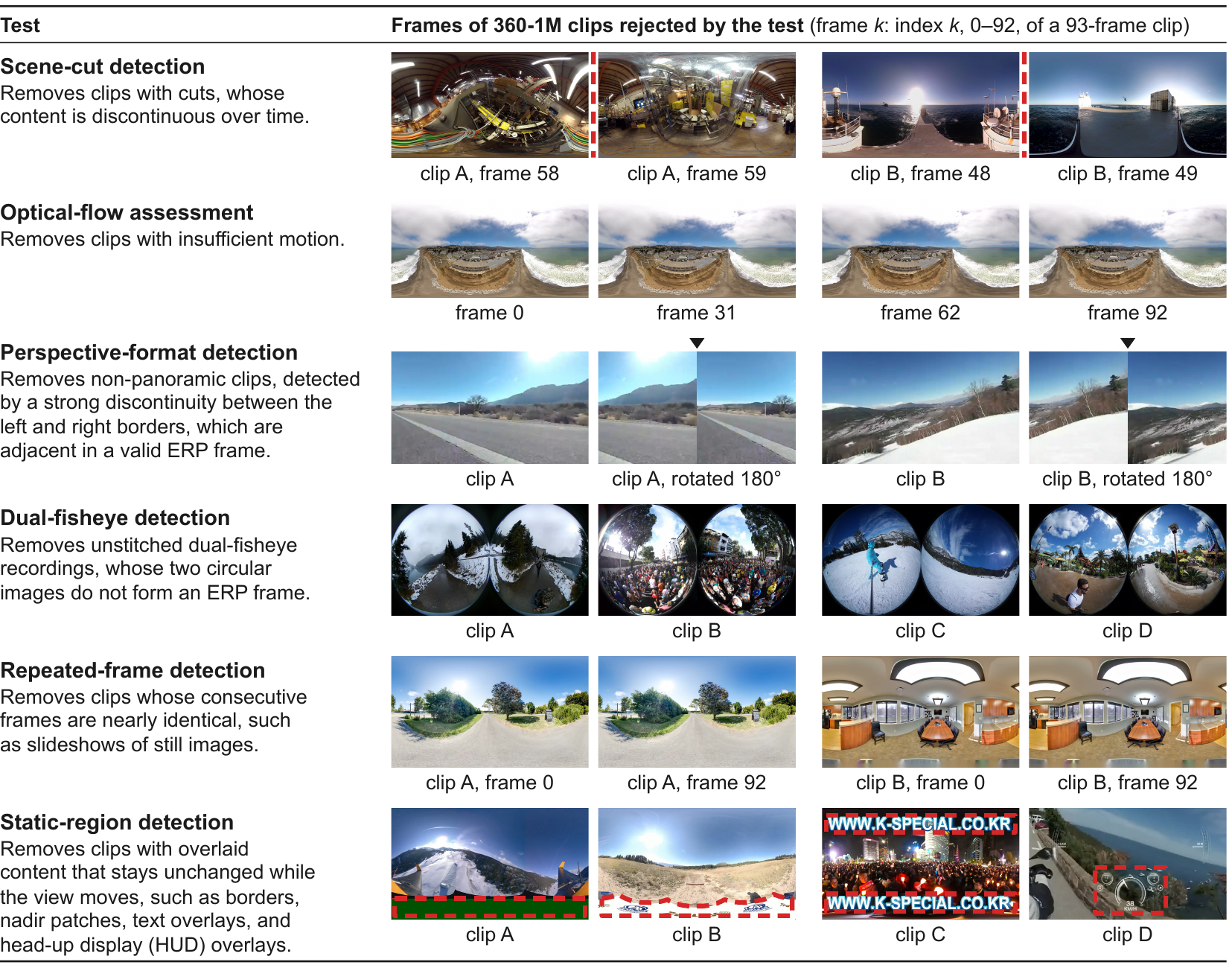}
    \caption{\textbf{Examples of 360-1M clips removed by each
    automatic test} (one row per test, selected examples).
    Scene cut: the dashed line marks the cut between adjacent
    frames. Optical flow: the view moves only slightly over the
    clip. Perspective format: an ordinary perspective video, shown
    as is and rotated by $180^\circ$ in longitude so that its left
    and right borders meet at the center (triangle); in an ERP
    frame these borders are adjacent and the content would
    continue, whereas here it breaks. Dual fisheye: two circular
    images instead of an ERP frame. Repeated frames: consecutive
    frames are identical, so frames 0 and 92 show the same
    picture; unlike the optical-flow test, which measures the
    overall motion of a clip, this test also removes clips that
    freeze for only part of their duration. Static region: the
    dashed boxes mark content that stays fixed while the view
    changes: a bottom band, a nadir patch, text overlays,
    and a HUD overlay.}
    \label{fig:curation_tests}
\end{figure*}

360-1M~\citep{wallingford2024scene} is collected from web videos
tagged as $360^\circ$, but we found that many of them are unsuitable as
panoramic training data after thorough investigation (Fig.~\ref{fig:curation_tests}): some
are unstitched dual-fisheye recordings or ordinary perspective
videos rather than ERP panoramas, and others carry blurred or
logo patches over the nadir or overlaid displays. Each source
video is divided into clips, and a clip is retained only if it passes all six automatic tests:
\begin{itemize}
    \item \emph{Scene-cut detection} removes clips with scene cuts, whose content is discontinuous over time, since we cannot robustly apply Pi3 for point cloud construction.
    \item \emph{Optical-flow assessment} removes clips with insufficient motion, from which camera motion cannot be learned.
    \item \emph{Perspective-format detection} removes
    non-panoramic clips, such as $180^\circ$ or pinhole videos, which were also included in the dataset and later identified by a subsequent study~\citep{luo2025beyondframe}. 
    Such clips are detected by a strong discontinuity
    between the left and right borders, which should be adjacent in a
    valid ERP frame.
    \item \emph{Dual-fisheye detection} removes unstitched
    dual-fisheye recordings, whose two circular images do not
    form an ERP frame. Precise stitching requires calibration that is hard to obtain from in-the-wild web data.
    \item \emph{Repeated-frame detection} removes clips whose
    consecutive frames are nearly identical, such as slideshows
    of still images.
    \item \emph{Static-region detection} removes clips with
    overlaid content that stays unchanged while the view moves,
    such as borders, nadir patches, text overlays, and
    head-up display (HUD) overlays. Such content is artificial and interferes with point cloud construction and natural scene generation.
\end{itemize}

\subsection{Multi-view Perspective Video Reprojection}
\label{app:multicam_projection}

Driving datasets provide no panoramic videos. Each driving clip
is recorded by several calibrated perspective cameras mounted on
the vehicle. We therefore reproject the multi-view camera clips onto the ERP canvas as partial observations that supervise Stage~II training.

\textbf{Reprojection.}
Each perspective camera view $j$ is reprojected onto the ERP using the intrinsics $\mathbf{K}_j$ and camera-to-ego rotation $\mathbf{R}_j$.
A target ray $\mathbf{d}$ on the ERP maps into camera $j$ as
\begin{equation}
    \mathbf{u}_j \sim \mathbf{K}_j\,\mathbf{R}_j^{\top}\mathbf{d}.
\end{equation}
The mapping is valid if $\mathbf{d}$ lies in front of camera $j$ and
$\mathbf{u}_j$ falls inside the image of camera $j$. Each ray
takes its color from a single valid camera, the one whose
optical axis is closest to the ray. 

We do not apply blending,
depth warping, or inpainting. Every supervised pixel comes from a real camera observation. Regions that no camera observes, such as those
above and below the rig, stay empty.

\begin{figure*}[t]
    \centering
    \includegraphics[width=\textwidth]
    {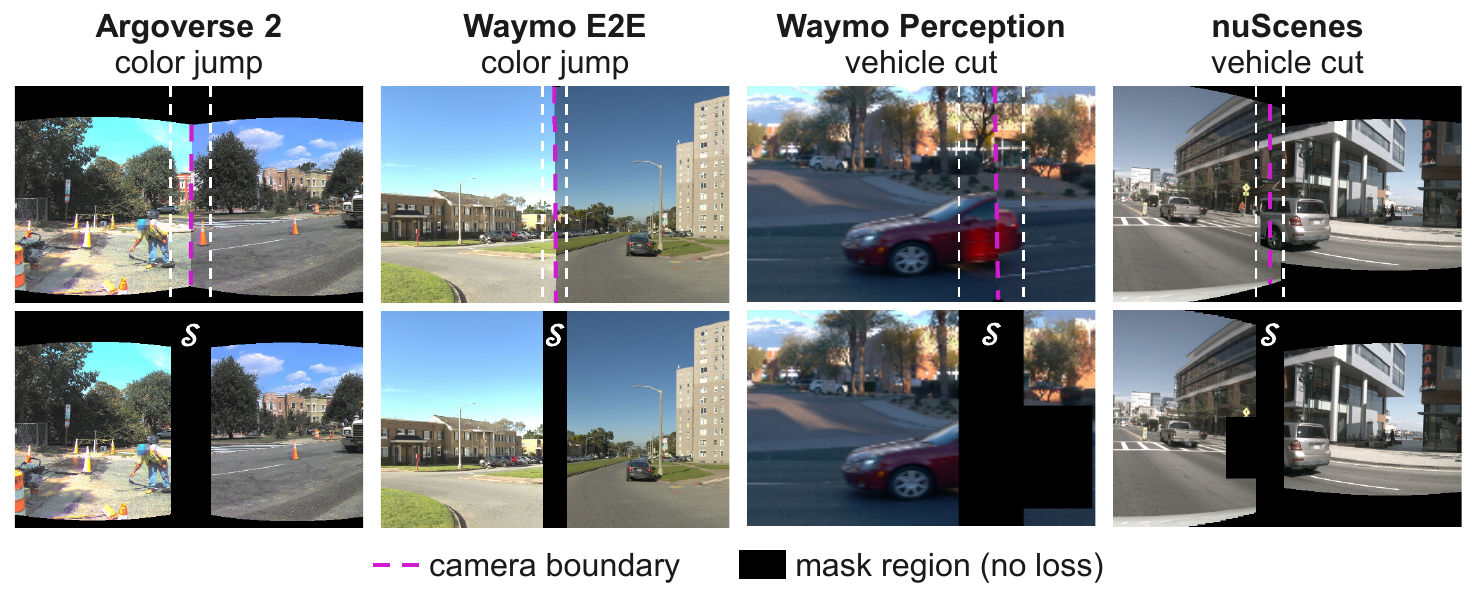}
    \caption{
    \textbf{Partial-ERP construction across different camera rigs.}
    Top: projected ERP observations with camera boundaries
    marked in magenta and the seam band bounded by white dashed
    lines; column labels name the artifact at the boundary.
    Bottom: the corresponding masked
    targets, where black regions are excluded from direct RGB
    supervision. $\mathcal{S}$ marks the seam band
    ($\mathcal{M}_2$); the additional black blocks in the Waymo
    Perception and nuScenes examples are vehicle masks
    ($\mathcal{M}_{1,t}$). nuScenes is reserved for evaluation.
    }
    \label{fig:data_multis}
\end{figure*}

\textbf{Artifacts and masks.}
The rotation-only projection treats all cameras as sharing one
center, whereas adjacent cameras differ in optical center,
capture time, and exposure. The projected views therefore
disagree at camera boundaries and produce color seams and
truncated objects. To keep both artifacts out of supervision,
the seam mask removes a band around each camera boundary, and
the vehicle mask removes nearby vehicles cut by a camera
boundary (Sec.~\ref{sec:data} and Fig.~\ref{fig:data_pipeline}). Stage~II thus
supervises only the reliable pixels of each frame, and
Fig.~\ref{fig:data_multis} shows the artifacts and the resulting
masks for each camera rig.

\begin{figure*}[t]
    \centering
    \includegraphics[width=\textwidth]{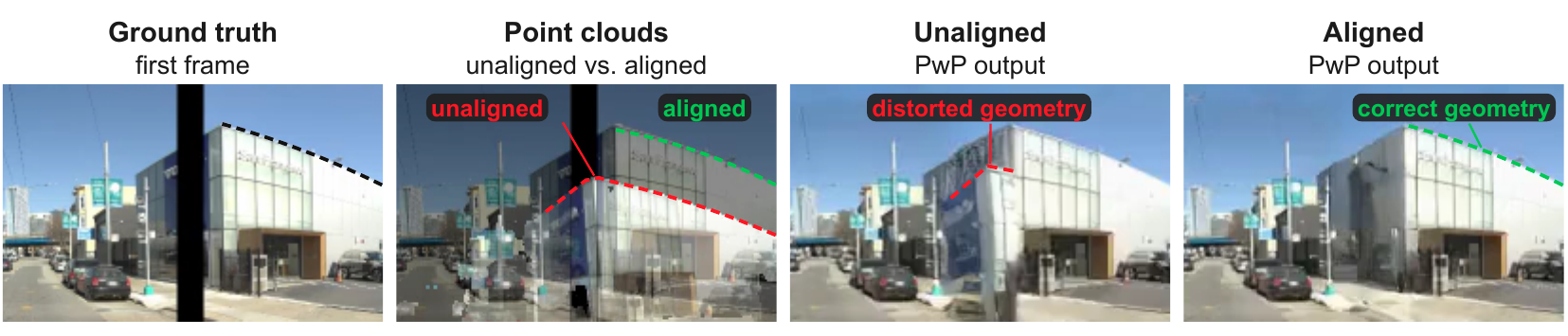}
    \caption{\textbf{Effect of common-center reprojection on a
    driving clip.} From left: the ground-truth initial frame; the
    two point clouds overlaid, where the opaque layer is
    reconstructed from the raw camera images (unaligned) and the
    semi-transparent layer from the common-center views
    (aligned); and the PwP outputs conditioned on the geometric
    control rendered from the unaligned and the aligned point
    cloud. Dashed lines trace the top edge of the same building
    in each panel.}
    \label{fig:pcd_alignment}
\end{figure*}

\section{Conditioning and Stage-I Training Details}

\subsection{Geometric Camera-Control Construction}
\label{app:geometry_control}

The geometric control is a point cloud of the initial frame
rendered onto the ERP canvas along a camera trajectory
(Sec.~\ref{sec:stage1}). Constructing the
geometric control takes three steps. Common-center views are
prepared as the Pi3 input, Pi3 reconstructs the point cloud and
estimates the trajectory, and the point cloud is rendered along
the trajectory into an ERP point-cloud video.

\textbf{Common-center views.}
The partial ERP observation of a driving clip assumes that all
cameras share one center at the vehicle
(Sec.~\ref{app:multicam_projection}), whereas the real cameras
sit at different positions on the vehicle. Pi3 applied
to the raw camera images recovers the scene from the real camera
positions, so the resulting point cloud does not align with the
partial ERP observation. Conditioned on the misaligned point
cloud, the generated video shows distorted structures, such as
the building in Fig.~\ref{fig:pcd_alignment}. The point cloud
must therefore align with the RGB frames that the model learns
to generate. To achieve the alignment, Pi3 takes common-center
views rendered with the same rotation-only projection as the
partial ERP observation. Each frame is rendered into eight
perspective views at the vehicle center with a $90^\circ$
horizontal field of view at $45^\circ$ yaw intervals, and the
eight views together cover the full horizontal extent of the
scene. The point cloud reconstructed from the common-center
views then aligns with the partial ERP observation, and the
generated video keeps the correct geometry
(see Fig.~\ref{fig:pcd_alignment} for results after the correction). The driving test clips follow
the same procedure. Panoramic videos in Stage~I need no
rendering, because every ERP frame already has a single camera
center, and the eight common-center views are cut directly from
the ERP frames.

\textbf{Point cloud and trajectory.}
We run Pi3 twice to obtain the initial-frame scene point cloud and the temporal camera trajectory.
The first run reconstructs the scene point
cloud from the eight common-center views of the initial frame.
The second run estimates the camera trajectory from the
center views, the common-center views at yaw $0^\circ$, of all
93 frames. 
The two Pi3 runs are independent, so their camera
poses lie in different coordinate frames and at different
scales. Both runs contain the center view of the initial frame,
and the shared view is used to match the pose and the depth
scale of the second run to the first run. 
The aligned trajectory
thus places the camera consistently inside the point cloud.

\textbf{Rendering the point-cloud video.}
We denote the reconstructed point cloud as
$\mathcal{Q}=\{\mathbf{q}_i\}_{i=1}^{N}$ and the temporal
camera trajectory as
$\mathcal{T}=\{\mathbf{T}_t\}_{t=0}^{T-1}$, where
$\mathbf{T}_t\in SE(3)$. The geometric control at time $t$ is
\begin{equation}
    \mathbf{C}_t
    =
    \mathcal{R}_{\mathrm{ERP}}
    \left(
        \mathcal{Q}, \mathbf{T}_t
    \right),
    \qquad t=0,\ldots,T-1,
\end{equation}
where $\mathcal{R}_{\mathrm{ERP}}$ renders the points of
$\mathcal{Q}$ visible from camera pose $\mathbf{T}_t$ onto the
ERP canvas. The resulting ERP point-cloud video
$\mathbf{C}=\{\mathbf{C}_t\}_{t=0}^{T-1}$ serves as the geometric
control along the prescribed camera trajectory. During
training, $\mathcal{T}$ is the original camera trajectory of the
training video as estimated by the second Pi3 run. At inference,
the original camera trajectory can be replaced by a
user-specified trajectory to generate different camera motions. For evaluation, we use the original trajectory for all comparisons.

\subsection{Mask Conditioning}
\label{app:stage1_masks}

The Stage-I mask pool covers the observation patterns PwP may
receive at inference. Each mask is the ERP footprint of what a set
of cameras or a partial panorama observes. The masks are drawn
from four groups.
\begin{itemize}
    \item \emph{Driving rigs.}
    \begin{itemize}
        \item Real driving camera layouts.
        \item A single forward-facing car camera.
        \item Car rigs of three to seven cameras with some
        cameras dropped.
    \end{itemize}
    \item \emph{Free cameras.}
    \begin{itemize}
        \item A single perspective camera with arbitrary
        orientation, field of view, and aspect ratio.
        \item A $150$--$220^\circ$ fisheye.
        \item Two to six cameras in arbitrary directions.
    \end{itemize}
    \item \emph{Partial panoramas.}
    \begin{itemize}
        \item A partial panoramic band.
        \item A panorama with holes such as nadir or zenith caps.
    \end{itemize}
    \item \emph{Coverage extremes.}
    \begin{itemize}
        \item An almost empty observation.
        \item The complete panorama.
    \end{itemize}
\end{itemize}
In the driving-rig and free-camera families, small regions
inside the view are occasionally removed to mimic occluders.

For each training sample, one mask is sampled at the sequence
level and applied consistently throughout the entire video.
The mask stays fixed because the camera layout does not change during capture. Different masks are sampled for different videos to expose the model to various spatial patterns across training samples. 

In Stage I, the sampled mask is applied not only to the RGB
initial frame but also to the point-cloud control. In every
frame, the regions of $\mathbf{C}$ that fall outside
the sampled mask are removed. The masked regions
therefore contain neither appearance nor geometry, and the model
learns to synthesize them only from the visible content and the
text prompt, as the model needs to synthesize unobserved regions at inference.
The original complete ERP video serves as the training target that supervises the full-coverage ERP synthesis.

\subsection{Spherical Components}
\label{app:spherical}

A pretrained video generator treats an ERP frame as an
ordinary planar image and therefore ignores two properties
of the sphere: rows near the poles cover much less spherical
area than rows near the equator, and the left and right
borders are adjacent on the sphere. Following prior panoramic
generators~\citep{wang2024360dvd,xia2025panowan,feng2026dit360,jiang2026panoworld}, we adopt two components to account for both properties and use both in Stage I and
Stage II.
First, we use a \emph{spherical area-weighted} rectified-flow
loss, in which each latent row is weighted by the cosine of
its latitude, proportional to the spherical area it covers~\citep{wang2024360dvd,jiang2026panoworld},
and the loss is normalized by the total weight. In Stage II,
this weight is combined with the latent validity mask
(Sec.~\ref{sec:adaptation}). Second, we use \emph{seam
handling}, which consists of two changes. We apply circular
padding along the width~\citep{wang2024360dvd,feng2026dit360,xia2025panowan} in the convolutions of the video VAE,
so that the two borders are encoded and decoded as neighbors
without changing the VAE weights. We also add a spherical
positional encoding, related in spirit to the latitude-aware
encoding of~\citet{jiang2026panoworld}: the unit vector at the latitude and
longitude of each token is mapped by a small MLP and added to
the token, alongside the original 3D RoPE. Because this unit
vector varies continuously across the $\pm180^\circ$ boundary,
tokens on the two sides of the seam receive nearby encodings,
unlike the planar width index used by RoPE. The output layer
of the MLP is zero-initialized, so the pretrained model is
unchanged at the start of training.

\begin{table}[b]
\centering
\caption{
Ablation of the spherical area-weighted loss and seam
handling. All variants are Stage-I models (PwP$^{\dagger}$)
trained with identical data and schedule and evaluated on
360-1M (general scenes) under full-view. Full-sphere metrics
are latitude-weighted; seam metrics are computed at the
$\pm180^\circ$ boundary. \textbf{Bold} denotes the best result.
}
\label{tab:ablation_area_seam}

\scriptsize
\setlength{\tabcolsep}{0pt}
\renewcommand{\arraystretch}{1.02}
\begin{tabular*}{\columnwidth}{@{\extracolsep{\fill}}ccrrrrrr}
\toprule
& & \multicolumn{3}{c}{Full sphere}
& \multicolumn{3}{c}{Seam} \\
\cmidrule(lr){3-5} \cmidrule(lr){6-8}
\shortstack{Area\\loss} & Seam
& \shortstack{WS-PSNR\\$\uparrow$}
& \shortstack{WS-SSIM\\$\uparrow$}
& \shortstack{WS-LPIPS\\$\downarrow$}
& \shortstack{LPIPS\\$\downarrow$}
& \shortstack{DS\\$\downarrow$}
& \shortstack{L-R\\$\uparrow$} \\
\midrule
$\times$ & $\times$
& 15.48 & 0.471 & 0.340 & 0.366 & 2.530 & 0.9821 \\
\checkmark & $\times$
& 15.77 & 0.479 & 0.341 & 0.367 & 2.598 & 0.9824 \\
$\times$ & \checkmark
& 15.63 & 0.477 & 0.351 & 0.353 & 1.463 & 0.9842 \\
\checkmark & \checkmark
& \textbf{16.14} & \textbf{0.490} & \textbf{0.326}
& \textbf{0.345} & \textbf{1.447} & \textbf{0.9857} \\
\bottomrule
\end{tabular*}
\end{table}

Table~\ref{tab:ablation_area_seam} ablates the two spherical
components described above. All four variants are
Stage-I models (PwP$^{\dagger}$) trained with identical data
and schedule, differing only in whether area weighting and
seam handling are used, and are evaluated on 360-1M (general
scenes) under full-view. We report
latitude-weighted WS-PSNR, WS-SSIM, and WS-LPIPS following the
spherical weighting of~\citep{sun2017wspsnr}, and three seam
metrics at the $\pm180^\circ$ longitude: LPIPS on a narrow band
spanning both sides of the seam, the Discontinuity
Score (DS)~\citep{christensen2024geometry}, which measures edge
discontinuity across the seam, and left-right consistency
(L-R)~\citep{dong2025panolora}, the cosine similarity between
the leftmost and rightmost pixel columns. DS and L-R are
computed per frame and averaged over frames and sequences.

\begin{figure*}[t]
    \centering
    \includegraphics[width=0.75\textwidth]{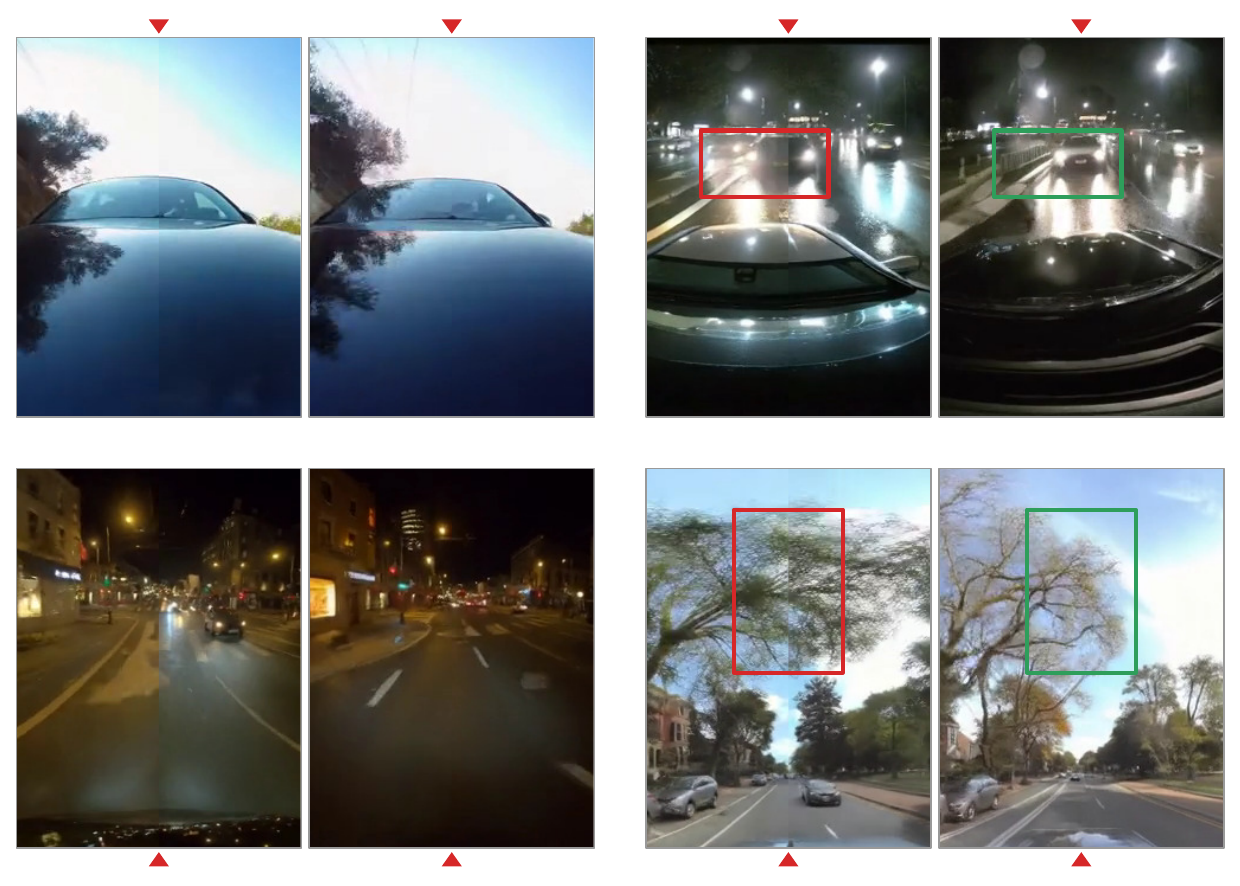}
    \caption{
    \textbf{Seam at the $\pm180^\circ$ boundary.} Each pair
    shows the same frame of the same held-out clip: left, PwP
    trained without the spherical components (area weighting
    and seam handling); right, PwP with both. Every panorama
    is rotated by $180^\circ$ in longitude so that its left and
    right borders meet at the center of each crop (red
    triangles). Without the spherical components, a visible
    seam appears where the two borders meet (zoom in for a better view); with them, scene
    content is more continuous across the boundary. Red boxes
    highlight objects disrupted by the seam; green boxes
    highlight the corresponding regions with spherical
    components. Table~\ref{tab:ablation_area_seam} provides the
    quantitative comparison. Examples are selected from 360-1M
    under full-view input (the complete ERP first frame) and
    from the driving datasets under multi-view input (all
    camera views of the first frame).
    }
    \label{fig:sphere_seam}
\end{figure*}

The two
components address different problems. Area weighting alone
slightly improves full-sphere fidelity (WS-PSNR and WS-SSIM) but leaves
the seam metrics essentially unchanged. Seam handling alone substantially
reduces the discontinuity at the seam, lowering DS by about 40\%,
with only small changes in full-sphere quality. Combining
both yields the best result on every metric, indicating that
the two components are complementary.
Fig.~\ref{fig:sphere_seam} illustrates the seam qualitatively
with and without the spherical components.

\section{Stage-II Training Details}

\subsection{Latent Validity Mask}
\label{app:latent_mask}

The latent validity mask used in the Stage-II objective is
\begin{equation}
    G
    =
    1-
    \mathcal{A}_{\max}
    \left(
        \mathcal{D}_{r_s,r_t}
        (1-\mathbf{M})
    \right),
\end{equation}
where $\mathcal{D}_{r_s,r_t}$ dilates the invalid regions with
a 3D max filter by a spatial margin $r_s$ of one latent cell,
i.e., the spatial downsampling factor of the video VAE, and a
temporal margin $r_t$ of one frame, and $\mathcal{A}_{\max}$ max-pools
the result to the spatiotemporal latent resolution.

\textbf{Why supervision is masked.}
In the masked target
$\widetilde{\mathbf{Y}}=\mathbf{M}\odot\mathbf{Y}^{\mathrm{obs}}$
(Sec.~\ref{sec:adaptation}), unobserved and
excluded regions are set to black. Supervising them would
teach the model to output black in these regions instead of
plausible content. The remaining pixels are not all reliable
either: seam bands where adjacent cameras differ in color and
exposure, and nearby objects that appear truncated or
inconsistent because adjacent cameras differ in optical center
and capture time (Sec.~\ref{app:multicam_projection},
Fig.~\ref{fig:data_multis}). Supervising these would train the
model to reproduce such seams and inconsistent objects. We
therefore exclude both from the loss instead of filling them
with synthesized content.

\textbf{Why the mask is applied in latent space.}
The loss is computed on VAE latents, and each latent is
computed from a spatiotemporal neighborhood of pixels that
extends beyond its own block. A latent near a mask boundary
therefore also encodes the excluded pixels next to it, so
supervising it would still pass their artifacts into training.
Dilating the invalid regions by one latent cell in space and
one frame in time before max-pooling ensures that a latent
location is supervised only if all pixels in its block, and in
the margin around it, are valid. Latents with
$G=0$ are still generated but receive no loss; their
content comes from the Stage-I prior.

\subsection{Effect of Panoramic Initialization}
\label{app:init_ablation}

\begin{figure*}[t]
    \centering
    \includegraphics[width=\textwidth]
    {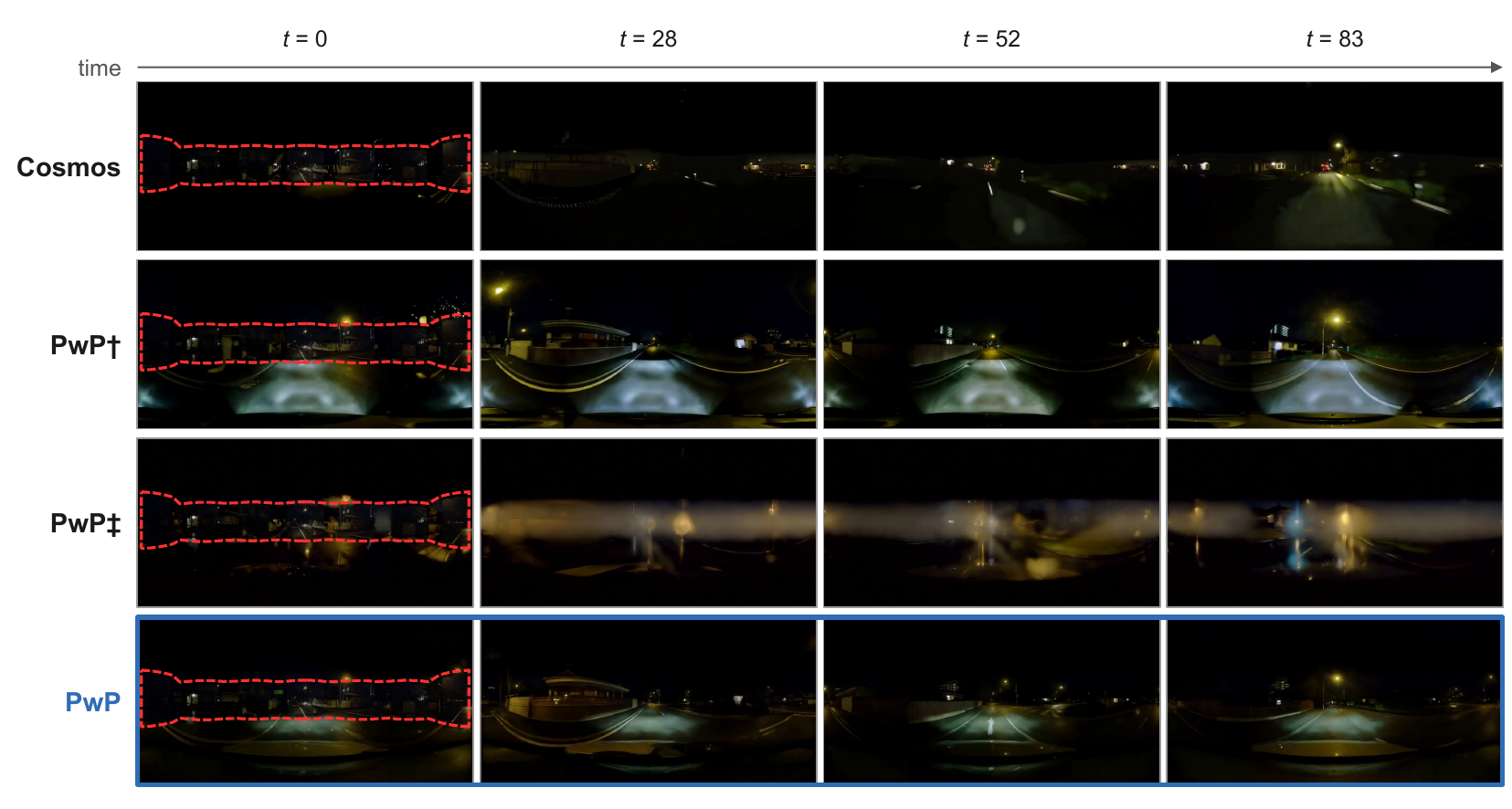}
    \caption{
    Qualitative ablation of panoramic initialization on
    nuScenes under multi-view input. Rows follow
    Table~\ref{tab:ablation_main}: the pretrained Cosmos checkpoint,
    PwP$^{\dagger}$ (Stage I only), PwP$^{\ddagger}$
    (Stage II only), and PwP (Stage I followed by Stage II);
    columns show frames $t$. Red dashed boxes in the $t=0$
    column mark the regions observed in the initial frame.
    }
    \label{fig:ablation_nuscenes}
\end{figure*}

Table~\ref{tab:ablation_main} ablates the
two training stages and shows that Stage I is necessary in the
target domain.
Figure~\ref{fig:ablation_nuscenes} complements it with a
representative sequence from the unseen nuScenes dataset.
Outside the regions observed in the initial frame (red dashed
boxes), the pretrained Cosmos checkpoint and PwP$^{\ddagger}$
leave large black, uninformative regions, whereas
PwP$^{\dagger}$ and PwP
synthesize scene content there that remains visible throughout
the sequence.

\section{Training Configuration}
\label{app:training}

Table~\ref{tab:training} lists the optimization settings of both
stages. Both stages use AdamW with $\beta=(0.9, 0.999)$ and weight
decay $0.001$, bfloat16 precision, and 93-frame clips with one clip
per GPU on eight GPUs (global batch size 8), without gradient
accumulation. The learning rate is set relative to a base rate:
over the first 100 iterations the multiplier rises linearly from
$1\times10^{-6}$ to its maximum of $0.5$, and then decays linearly
toward its minimum of $0.2$, which is reached at the end of the
decay cycle. Stage II reaches this minimum at its
final iteration, whereas Stage I stops at iteration 1{,}250 of its
5{,}000-iteration cycle, at about $0.43\times$ the base rate.

Stage I is initialized from the public Cosmos-Transfer2.5-2B
depth-control checkpoint~\citep{ali2025world}
(\texttt{general/depth}, UUID \texttt{626e6618}), the default depth
model of the release, and Stage II from the final Stage-I
checkpoint. Training maintains an exponential moving average (EMA)
of the model weights, and we use the EMA weights saved at the final
iteration of each stage. In the ablation of
Table~\ref{tab:ablation_main}, PwP$^{\dagger}$ is this Stage-I
checkpoint, and PwP$^{\ddagger}$ applies the Stage-II schedule
directly to the Cosmos-Transfer2.5-2B checkpoint. Each stage fits in
the memory of eight 80\,GB GPUs such as the NVIDIA A100; we trained
on eight NVIDIA H200 GPUs, which only affects training speed.

\begin{table}[b]
\centering
\caption{Training configuration of the two stages. The learning
rate is the base rate times the multiplier.}
\label{tab:training}
\small
\setlength{\tabcolsep}{4pt}
\begin{tabular}{l*{2}{>{\centering\arraybackslash}p{2.2cm}}}
\toprule
 & Stage I & Stage II \\
\midrule
Initialization & Cosmos (depth) & Stage I \\
Iterations & 1{,}250 & 1{,}120 \\
Base learning rate & $1\times10^{-4}$ & $2\times10^{-5}$ \\
Multiplier, start & $1\times10^{-6}$ & $1\times10^{-6}$ \\
Multiplier, maximum & 0.5 & 0.5 \\
Multiplier, minimum & 0.2 & 0.2 \\
Warm-up iterations & 100 & 100 \\
Decay cycle (iterations) & 5{,}000 & 1{,}120 \\
Global batch size & 8 & 8 \\
Weights used & EMA, final & EMA, final \\
\bottomrule
\end{tabular}
\end{table}

\section{Evaluation Details}

\subsection{Q-Align Evaluation Protocol}
\label{app:qalign}

For Q-Align~\citep{wu2024qalign}, we do not evaluate the
full ERP directly, because the base model used in the protocol was not trained on ERP. Each generated ERP video is projected
into eight equatorial perspective video clips with yaw
angles spaced by $45^\circ$ and a $90^\circ\times90^\circ$
field of view, which together cover all directions within
about $\pm45^\circ$ latitude. 

Because the compared methods
generate videos ranging from 25 to 93 frames, we map each output frame to its corresponding timestep on a common
93-frame timeline, 
and every method is evaluated at the same
25 timesteps with nearly equal spacing (frame indices $0, 4, 8, 12, 15, \ldots, 88, 92$). Every output contains a frame at each selected timestep, so no temporal interpolation is needed.
Each clip is evaluated using the Q-Align video scorer.

\subsection{Camera Trajectory Accuracy}
\label{app:camera_accuracy}

We measure how faithfully each generated video follows the
prescribed camera trajectory on 360-1M (driving scenes).
Every video, including the reference, is evaluated at the
same 25 timesteps as the Q-Align evaluation
(Sec.~\ref{app:qalign}) and at $1024\times512$. The frames
at these timesteps are extracted losslessly.
The trajectory of every clip is re-estimated with
Pi3~\citep{wang2026pi} with an identical pipeline, the
second Pi3 run of Sec.~\ref{app:geometry_control}, which
estimates the camera poses from the center views of all frames. Each trajectory is expressed
relative to its first camera, the reference path is
normalized to unit length, and a single least-squares scale
is fitted to the generated translations to remove the scale
ambiguity of monocular estimation. Because the same estimator
is applied to every video, estimator-specific errors are
common to all methods. We report the mean rotation and
translation errors, the absolute trajectory error (ATE) after
Sim(3) alignment~\citep{umeyama1991least}, relative pose
errors over short ($\delta=1$) and long ($\delta=8$) steps,
and CamMC~\citep{he2025cameractrl}.
As shown in Table~\ref{tab:camera_pose}, PwP achieves the
lowest mean error on every metric. OmniRoam conditions on
camera translation only~\citep{liu2026omniroam} and thus
cannot follow the rotations of the prescribed trajectory.
PwP also attains clearly lower translation errors than
OmniRoam.

\section{Panoramic Video Super-Resolution}
\label{app:sr}

\textbf{Motivation.} Resolution is a bottleneck in $360^\circ$
video generation: an ERP frame spreads its pixels over the full
sphere, so each view occupies only a small fraction of the frame.
At the $1024\times512$ output resolution of PwP, a $90^\circ$
field of view spans only 256 ERP columns. Prior
panoramic generators~\citep{luo2025beyondframe,tan2025imagine360}
therefore upsample their outputs with pretrained video super-resolution (SR) models.
Argus~\citep{luo2025beyondframe}, for example, upsamples its
in-the-wild results with the pretrained video SR model
VEnhancer~\citep{he2024venhancer}, combined with the blended
decoding of Argus. Such models are trained almost exclusively on perspective
videos, whose statistics differ from those of ERP frames; applied
to ERP videos, they can reintroduce seams~\citep{wu360anything} or
fail to recover fine detail~\citep{li2026cubecomposer}. We therefore
train an SR model specialized for the panoramic domain by
fine-tuning STCDiT~\citep{chen2025stcdit} on native 4K $360^\circ$
videos, and use it to upscale PwP outputs to $3840\times1920$. SR is
not applied to any reported result, and we will release the model
to the community.

\textbf{Data.} We collect $360^\circ$ videos from
360-1M~\citep{wallingford2024scene} at their original resolution,
keep those with a native width of at least 3840 pixels, and split them by source video into 1,627 training clips and 50
held-out clips, so that no source video appears in both splits.
Each clip contains 93 frames. The ground truth is at
$3840\times1920$, and the SR input is obtained by downsampling it
to $1024\times512$, the output resolution of PwP.

\textbf{Training.} Starting from the released weights of
STCDiT~\citep{chen2025stcdit}, we fine-tune the diffusion
transformer with LoRA~\citep{hu2022lora} of rank 128 on our
training clips for two model sizes, Tiny and Large. To respect the
ERP geometry, we apply random horizontal circular shifts during
training, and at inference we circularly pad the left and right
borders and crop the padding afterwards, so that the output remains
continuous across the $\pm180^\circ$ boundary.

\begin{figure*}[t]
    \centering
    \includegraphics[width=\textwidth]{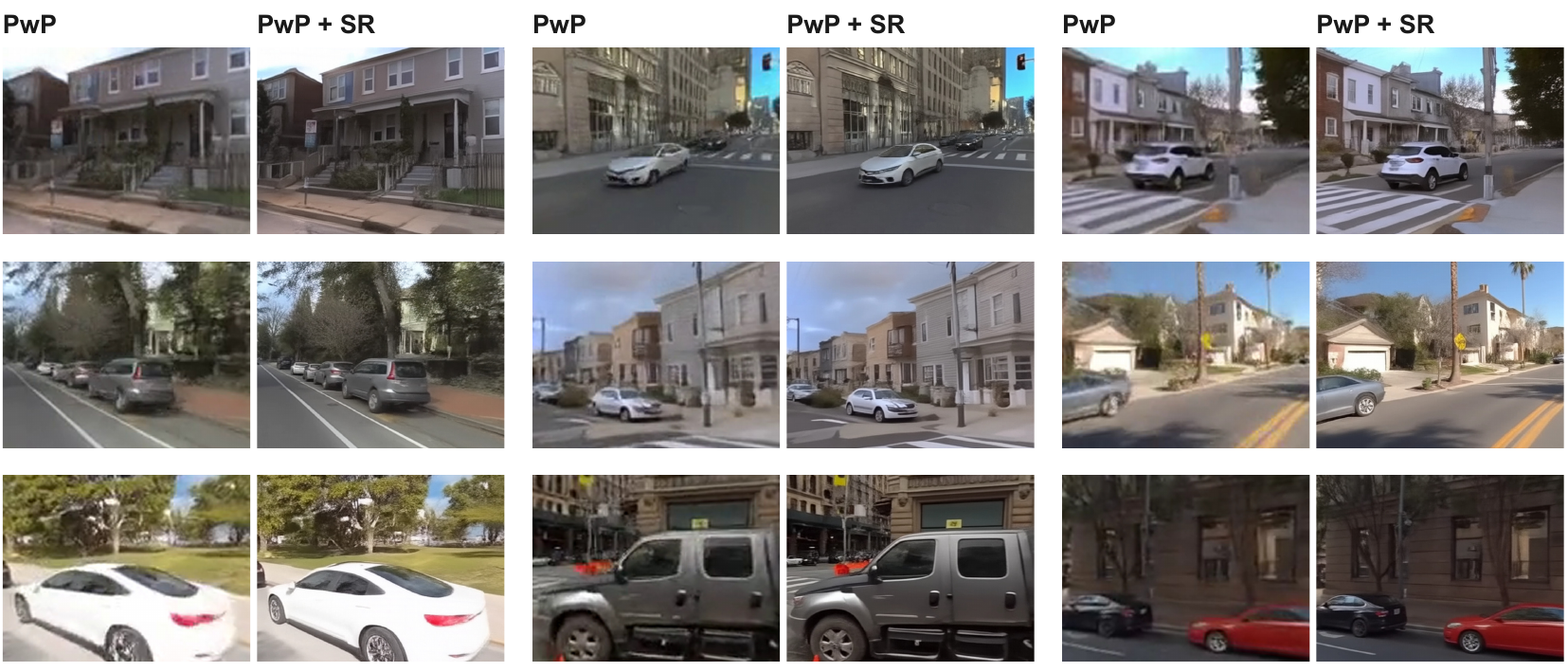}
    \caption{
    Panoramic SR on PwP outputs. Each pair shows the same
    perspective view of the same generated frame before SR (left,
    from the $1024\times512$ PwP output) and after SR (right, from
    the $3840\times1920$ upscaled output). After SR, edges and fine
    details become clearly sharper, such as window frames, lane
    markings, crosswalk stripes, and vehicle contours.
    }
    \label{fig:sr_qual}
\end{figure*}

\textbf{Evaluation.} We evaluate on the 50 held-out clips, using
the complete ERP frames and all 93 frames. We report PSNR,
SSIM~\citep{wang2004ssim}, LPIPS~\citep{zhang2018lpips}, and
DISTS~\citep{ding2022dists}, and compare against the released
STCDiT weights, which are trained on perspective videos.
As shown in Table~\ref{tab:sr}, fine-tuning on panoramic videos
improves all four metrics for both model sizes. The Large model
benefits the most, gaining 5.2\,dB in PSNR and reducing LPIPS and
DISTS by about two thirds.
Figure~\ref{fig:sr_qual} shows perspective views of PwP outputs
before and after SR.

\begin{table}[t]
\centering
\caption{
Panoramic SR on 50 held-out 4K $360^\circ$ clips
($1024\times512 \rightarrow 3840\times1920$).
Zero-shot: public STCDiT weights trained on perspective videos,
without fine-tuning.
Ours: fine-tuned with LoRA on 4K $360^\circ$ videos.
\textbf{Bold} denotes the best result.
}
\label{tab:sr}
\footnotesize
\setlength{\tabcolsep}{3pt}
\renewcommand{\arraystretch}{1.02}
\begin{tabularx}{\columnwidth}{@{}ll*{4}{>{\raggedleft\arraybackslash}X}@{}}
\toprule
Model & Weights
& PSNR $\uparrow$
& SSIM $\uparrow$
& LPIPS $\downarrow$
& DISTS $\downarrow$ \\
\midrule
STCDiT-Tiny
& Zero-shot & 31.16 & 0.919 & 0.117 & 0.076 \\
\rowcolor{pwprow}& Ours & 34.19 & 0.944 & 0.063 & 0.036 \\
\midrule
STCDiT-Large
& Zero-shot & 29.65 & 0.886 & 0.163 & 0.094 \\
\rowcolor{pwprow}& Ours & \textbf{34.89} & \textbf{0.951} & \textbf{0.053} & \textbf{0.029} \\
\bottomrule
\end{tabularx}
\end{table}

\vspace{1em}
\noindent\fbox{\parbox{\dimexpr\linewidth-2\fboxsep-2\fboxrule}{
\textbf{Video results are on our} \projectlink{project page}.}}

\end{document}